\documentclass[10pt,letterpaper]{article}
\usepackage{vdrapreprint}
\usepackage[hyphens]{url}
\usepackage{graphicx}
\usepackage{pdfpages}
\usepackage{natbib}
\usepackage{caption}
\usepackage{algorithm,algorithmic,amsmath,amsthm,amssymb,multirow,booktabs,xcolor}
\usepackage{newtxmath}

\newif\ifrevisions
\revisionsfalse
\newcommand{\rev}[1]{\ifrevisions\textcolor{blue}{#1}\else#1\fi}
\title{VDRA: Value Dispersion-Guided Rollout Allocation for Segment-level Policy Optimization}
\author{Van Thanh Pham\textsuperscript{1,2,3}\equalcontrib,
Duy Tung Doan\textsuperscript{2,3}\equalcontrib,
Dzung Nguyen\textsuperscript{3},\\
Dinh Viet Sang\textsuperscript{2},
Dung D. Le\textsuperscript{1},
Khac Hoai Nam Bui\textsuperscript{3}}
\affiliations{\textsuperscript{1}VinUniversity\\
\textsuperscript{2}Hanoi University of Science and Technology\\
\textsuperscript{3}Viettel Data Services and Artificial Intelligence\\
\texttt{thanh.pv@vinuni.edu.vn}, \texttt{tungdd11@viettel.com.vn}}
\begin{document}
\maketitle
\begin{abstract}
Reinforcement learning with verifiable rewards (RLVR) has emerged as a promising approach for improving the reasoning capabilities of large language models.
Trajectory-level methods provide only a single learning signal for an entire response,
whereas segment-level training enables finer-grained credit assignment by evaluating intermediate reasoning states.
However, existing segment-level approaches often rely on
\rev{learned process reward models, whose predictions are not directly grounded in verifiable outcomes, or Monte Carlo rollouts, which are typically allocated without regard to how precisely each state's value is already estimated.}
We propose VDRA, a \textbf{V}alue \textbf{D}ispersion-Guided \textbf{R}ollout \textbf{A}llocation framework that improves the efficiency of segment-level RLVR while retaining verifier-grounded Monte Carlo estimation.
VDRA redistributes a \rev{fixed budget of main rollouts according to prospective child-value dispersion, estimated before expansion with a lightweight short-horizon proxy, and weights each node by how its sampling error propagates to existing advantages through value backup.}
\rev{On mathematical reasoning benchmarks, VDRA improves macro-average accuracy over uniform segment-level allocation at the 1.5B and 7B scales, and on Qwen3-1.7B it reaches the highest accuracy among five RLVR methods after 10 training GPU-hours.}
\end{abstract}

\section{Introduction}

Reinforcement learning with verifiable rewards (RLVR) has become a
practical approach for improving language-model reasoning in domains
with objectively checkable outcomes, particularly mathematics and code
\cite{Guo_2025,wen2025reinforcementlearningverifiablerewards}.
Critic-free trajectory-level methods, including Group Relative Policy
Optimization (GRPO) and REINFORCE-style variants, optimize complete
responses using terminal rewards without training a separate value model
\cite{shao2024deepseekmathpushinglimitsmathematical,
ahmadian2024back,mroueh2025reinforcementlearningverifiablerewards}.
However, treating each response as a single optimization unit results in
coarse credit assignment: useful steps in unsuccessful responses cannot
be reinforced independently, whereas incorrect or unnecessary steps in
successful responses may still receive positive credit
\cite{guo2025segmentpolicyoptimizationeffective,yang2025treerpo}.

Segment-level RLVR addresses this limitation by assigning credit to
intermediate reasoning states. Process reward models provide dense
step-level supervision, but require a learned evaluator whose
miscalibration can propagate into policy optimization
\cite{uesato2022solvingmathwordproblems,
lightman2024verify,
wang2024mathshepherd,
zhang2025lessonsdevelopingprocessreward}.
Rollout-based approaches can instead estimate intermediate-state values
by sampling continuations and evaluating their terminal outcomes with a
verifier
\cite{kazemnejad2025vineppo,
zhang2024restmcts,
guo2025segmentpolicyoptimizationeffective}.
This retains outcome-grounded supervision without relying on a learned
critic, but can be computationally expensive because many intermediate
states require multiple continuations for reliable Monte Carlo
estimation.

Recent tree-based RLVR methods improve credit assignment and rollout
efficiency through on-policy tree search, segment-boundary selection,
uncertainty-guided branching, dynamic expansion, or pruning
\cite{guo2025segmentpolicyoptimizationeffective,
hou-etal-2025-treerl,
yang2025treerpo,
li2026treepo}.
Their primary emphasis is how the reasoning tree is constructed or how
advantages are formed from it. \rev{Adaptive allocation has also been studied across prompts \cite{nguyen2026adaptiverolloutallocationonline}, but not across the intermediate states within a single reasoning tree.} A complementary question remains less
explored: given a shared continuation budget, how should rollouts be
distributed across expandable nodes with different estimation
difficulties?

\rev{In this work, we introduce \textbf{V}alue \textbf{D}ispersion-Guided \textbf{R}ollout \textbf{A}llocation (VDRA), which formulates segment expansion as a resource-allocation problem to improve advantage estimation under a shared rollout budget. Our analysis shows that parent-baseline sampling error scales with prospective child-value dispersion and inversely with the number of sampled children. Through bottom-up value backup, this error propagates across the reasoning tree, affecting advantage estimates beyond the locally expanded node. By characterizing this propagation under a one-step oracle-child setting, we derive a structurally weighted allocation objective that accounts for both child-value dispersion and the influence of each node on existing advantage estimates.}

\noindent\textbf{Contributions.}
\rev{First, we establish a theoretical connection between node-wise rollout allocation and global advantage-estimation error in segment-level policy optimization. By characterizing error propagation through bottom-up value backups, we derive a structurally weighted allocation objective under a fixed-frontier, oracle-child setting.} Second, we introduce a lightweight short-horizon proxy for prospective child-value dispersion based on continuation-distribution discrepancies, requiring neither a learned process reward model nor complete evaluation of every candidate branch. Third, \rev{we evaluate dispersion-guided allocation on mathematical reasoning benchmarks with 1.5B, 1.7B, and 7B models, covering accuracy over three training seeds, GPU-hour efficiency, comparisons with PPO, DAPO and SAPO, component ablations, and frozen-policy diagnostics.}
\begin{figure*}[ht]
    \centering
    \includegraphics[width=\textwidth]{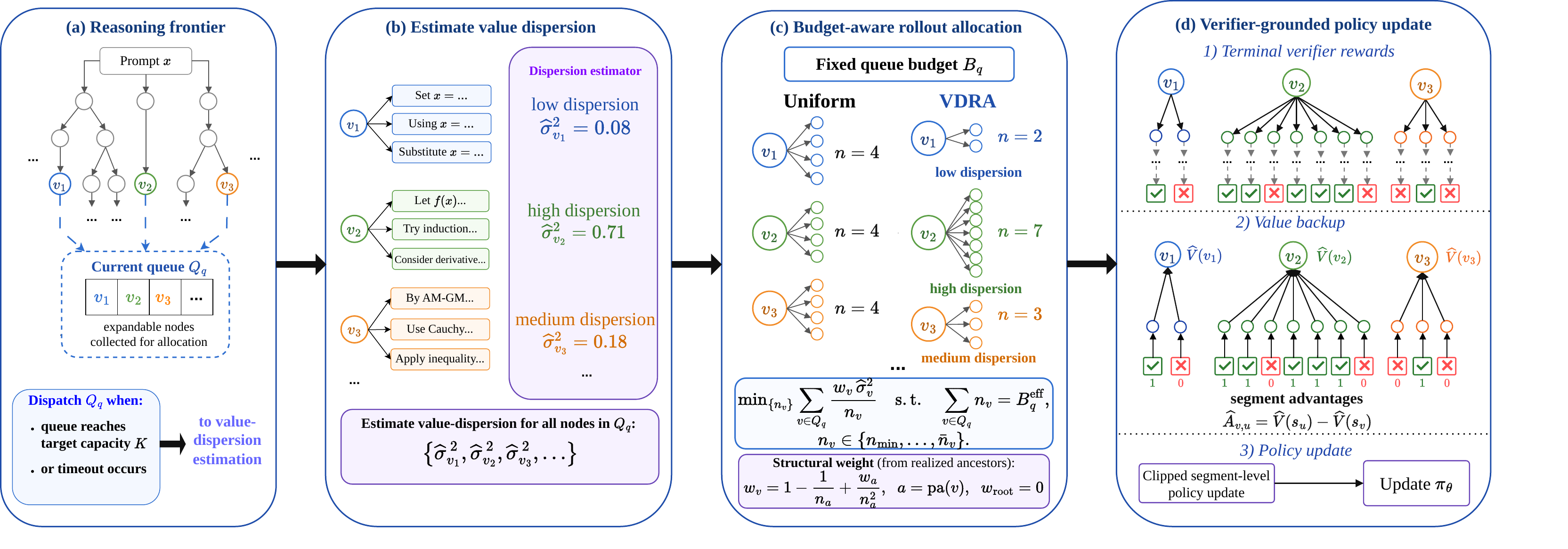}
    \caption{
    \textbf{Overview of VDRA.}
    (a) Expandable reasoning nodes, which may arise from different parents or tree depths, are collected into a queue $Q_q$ until the target capacity is reached or a timeout is triggered.
    (b) For each queued node, VDRA estimates its prospective value dispersion $\widehat{\sigma}_v^2$ from short candidate segments, using continuation discrepancies to characterize how strongly alternative next segments may change downstream values.
    (c) Given a shared budget $B_q$, \rev{VDRA solves the bounded integer allocation problem of Eq.~\eqref{eq:rollout-allocation}, weighting each node's estimated dispersion by its structural weight $w_v$, computed from the realized branching of its ancestors (Sec.~\ref{sec:mc-dispersion}),} while respecting per-node expansion limits.
    (d) The allocated continuations are rolled out to terminal responses and scored by the verifier; the resulting values are backed up through the reasoning tree to compute segment-level advantages, which are then used for the clipped policy update.
    }
    
    \label{fig:vdra_overview}
\end{figure*}
\section{Related Work}

\subsection{Reinforcement Learning with Verifiable Rewards}

Reinforcement learning with verifiable rewards (RLVR) trains reasoning policies using automatically checkable outcomes, avoiding human preference labels. GRPO estimates relative advantages from groups of sampled responses and removes the learned critic used in conventional policy optimization \cite{shao2024deepseekmathpushinglimitsmathematical}. Subsequent work has demonstrated this paradigm at scale and analyzed its objective and training dynamics \cite{Guo_2025,wen2025reinforcementlearningverifiablerewards,mroueh2025reinforcementlearningverifiablerewards}.

These methods, however, typically assign credit to the complete response. Useful intermediate steps in unsuccessful trajectories cannot be rewarded independently, while weak steps in successful trajectories may still receive positive credit. VDRA retains terminal-verifier supervision but operates on intermediate reasoning states.

\subsection{Segment-Level Credit Assignment}

Segment-level methods provide finer-grained supervision over intermediate reasoning states. Process reward models directly score individual steps, but require an additional learned evaluator whose errors may affect policy optimization \cite{uesato2022solvingmathwordproblems,lightman2024verify,zhang2025lessonsdevelopingprocessreward}. Verifier-grounded alternatives instead estimate partial-state values from terminally evaluated continuations: VinePPO uses Monte Carlo rollouts for critic-free credit assignment \cite{kazemnejad2025vineppo}, while SPO integrates segment construction, continuation-based evaluation, and segment-aware optimization \cite{guo2025segmentpolicyoptimizationeffective}. However, repeatedly sampling continuations from many intermediate states can be computationally expensive.

\rev{TreeRL and TreePO focus on constructing reasoning trees 
to explore diverse reasoning paths and obtain informative 
training signals} \cite{hou-etal-2025-treerl,li2026treepo}. 
\rev{Their approaches integrate branching-point selection 
and branching-budget assignment into the tree-construction 
process, relying on predefined rules or heuristic signals 
to guide exploration. In contrast, VDRA addresses a different 
problem: \textit{how to distribute a shared rollout budget across 
eligible reasoning nodes to improve value-estimation accuracy}. 
Rather than designing how the tree should grow to collect 
informative samples, we systematically derive an allocation 
objective from the relationship between rollout counts and 
advantage-estimation error. VDRA is therefore complementary 
to existing tree-construction methods and can be integrated 
with different branching schemes that expose eligible nodes 
for budget redistribution.}

\subsection{Adaptive Rollout Allocation}

Adaptive rollout allocation has been explored at the prompt level
\cite{nguyen2026adaptiverolloutallocationonline}.
\rev{VIP predicts prompt-level success probabilities with a Gaussian process over prompt embeddings, fitted to previously observed rollout outcomes. Intermediate reasoning states are instead generated on the fly, rarely recur, and have no observed outcomes when the allocation is made. VDRA therefore estimates allocation demand for each state from its own short continuations under the current policy, without a global predictive model.}

\section{Method}

We describe segment-level RLVR through three components: node
construction, tree expansion, and policy optimization. VDRA keeps thenode definition flexible and introduces value-dispersion-guided expansion together with a queue-structured segment-level update. This separation allows VDRA to reuse existing segment builders while isolating rollout allocation from the particular choice of reasoning boundaries.

\subsection{Problem Formulation}

Let \(x\sim\mathcal{D}\) be a training prompt and
\(y\sim\pi_\theta(\cdot\mid x)\) a generated reasoning response. A
deterministic verifier assigns the terminal reward \(R(x,y)\), yielding
the standard RLVR objective
\begin{equation}
    J(\theta)
    =
    \mathbb{E}_{\substack{x\sim\mathcal{D},\\
    y\sim\pi_\theta(\cdot\mid x)}}
    \left[R(x,y)\right].
    \label{eq:rlvr-objective}
\end{equation}

\paragraph{Segment-level reasoning tree.}
We represent generation as a rooted tree
\(\mathcal{T}=(\mathcal{V},\mathcal{E})\), where the root corresponds
to the prompt and each node \(v\) represents a reasoning prefix \(s_v\).
Sampling the next segment from \(v\) produces a child \(u\):
\[
    z_u\sim\pi_{\theta,\Phi}(\cdot\mid s_v),
    \qquad
    s_u=s_v\oplus z_u,
\]
where \(\Phi\) specifies the segment boundary. We use segments of at
most \(K\) newly generated tokens, following SPO
\cite{guo2025segmentpolicyoptimizationeffective}, although VDRA is
compatible with other segmentation rules.

\paragraph{Adaptive tree expansion.}
Let \(\mathcal{U}\subseteq\mathcal{V}\) denote the nonterminal nodes below the maximum depth \(D_{\max}\). If the base tree builder assigns each $v\in\mathcal U$
a default branching factor $n_v$,
the shared rollout budget is
$B_{\mathcal U}=\sum_{v\in\mathcal U}n_v$.
VDRA redistributes this budget by selecting integer branching factors
\(\{n_v\}_{v\in\mathcal{U}}\) satisfying
\begin{equation}
    \sum_{v\in\mathcal{U}}n_v
    \leq B_{\mathcal{U}}.
    \label{eq:shared-rollout-budget}
\end{equation}
Each node is expanded with \(n_v\) child segments until EOS or
\(D_{\max}\).

\paragraph{Bottom-up value estimation.}
Each leaf \(\ell\) is initialized by
\(\widehat V(s_\ell)=R(x,y_\ell)\). For a non-leaf node \(v\), let
\(\mathcal{C}(v)\) be its sampled children and
\(n_v=|\mathcal{C}(v)|\). Since appending segment \(z_u\) leads to
state \(s_u\),
\(Q^\pi(s_v,z_u)=V^\pi(s_u)\) and
\(A^\pi(s_v,z_u)=V^\pi(s_u)-V^\pi(s_v)\).
The corresponding estimates are propagated bottom-up:
\begin{equation}
    \widehat V(s_v)
    =
    \frac{1}{n_v}
    \sum_{u\in\mathcal{C}(v)}
    \widehat V(s_u),
    \qquad
    \widehat A_{v,u}
    =
    \widehat V(s_u)-\widehat V(s_v).
    \label{eq:bottom-up-estimation}
\end{equation}
Thus, \(n_v\) controls both parent-value accuracy and the number of
segment samples used for policy optimization.

\subsection{Queue-Structured Segment-Level Policy Optimization}
\label{sec:segment-optimization}

Each tree edge receives an individual learning signal. For edge
\((v,u)\), the empirical and oracle advantages are
\(\widehat A_{v,u}=\widehat V(s_u)-\widehat V(s_v)\) and
\(A^\star_{v,u}=V^\pi(s_u)-V^\pi(s_v)\), respectively.

\rev{\textbf{Policy update.} We use the same clipped segment-level objective for SPO and VDRA~\cite{guo2025segmentpolicyoptimizationeffective}. Let $\mathcal B$ denote a training batch of sampled edges and $\widetilde A_{v,u}$ the batch-whitened segment advantage. The policy loss is}
{\ifrevisions\color{blue}\fi
\[
\mathcal L_{\mathrm{policy}}(\theta)
=-\frac{1}{|\mathcal B|}\sum_{(v,u)\in\mathcal B}\ell_{v,u}^{\mathrm{clip}}(\theta),
\tag{P}\label{eq:policy-update}
\]}
\rev{where the per-segment contribution is}
{\ifrevisions\color{blue}\fi
\[
\begin{aligned}
\ell_{v,u}^{\mathrm{clip}}(\theta)
&=\Big\langle\min\big\{r_{u,t}(\theta)\widetilde A_{v,u},\\
&\quad \operatorname{clip}(r_{u,t}(\theta),1-\varepsilon,1+\varepsilon)
\widetilde A_{v,u}\big\}\Big\rangle_u,\\
r_{u,t}(\theta)&=\frac{\pi_\theta(z_{u,t}\mid s_v,z_{u,<t})}
{\pi_{\theta_{\mathrm{old}}}(z_{u,t}\mid s_v,z_{u,<t})}.
\end{aligned}
\]}
\rev{Here $\langle\cdot\rangle_u$ denotes the within-segment token reduction used by the shared baseline implementation, and $\varepsilon=0.2$. Each sampled edge is an individual optimization example with equal segment-level weight. VDRA controls continuation sampling and advantage estimation; its allocation coefficients do not enter Eq.~\eqref{eq:policy-update}.}

\rev{\textbf{Allocation criterion.}} Let \(\mathcal{E}\) be the generated edge set,
\(M=|\mathcal{E}|\), and \(H_u\) the policy-score vector of segment
\(z_u\). \rev{Holding the generated segments fixed, we measure the discrepancy of unwhitened segment-score gradients at the sampling policy by}
\begin{equation}
    \mathcal{L}_{\mathrm{grad}}
    =
    \left\|
    \frac{1}{M}
    \sum_{(v,u)\in\mathcal{E}}
    \bigl(\widehat A_{v,u}-A^\star_{v,u}\bigr)H_u
    \right\|_2^2.
    \label{eq:gradient-discrepancy}
\end{equation}
This quantity cannot guide allocation before expansion because both
the oracle advantages and score vectors are unavailable. We therefore
use the score-free surrogate
\begin{equation}
    \mathcal{L}_{\mathrm{adv}}
    =
    \frac{1}{M}
    \sum_{(v,u)\in\mathcal{E}}
    \bigl(\widehat A_{v,u}-A^\star_{v,u}\bigr)^2.
    \label{eq:advantage-surrogate}
\end{equation}
\rev{The score-free criterion isolates advantage-estimation accuracy from policy-score geometry. We minimize its controllable sampling component to select rollout counts, and use Eq.~\eqref{eq:policy-update} to optimize $\theta$ after value backup.}

Eligible nodes are collected into processing queues, and the rollout budget is redistributed locally within each queue. \rev{Queues may include nodes from different depths and prompts; each node's structural weight is determined by its existing ancestors, so no homogeneous branching or depth assumption is required. Queue-wise allocation holds other expansions fixed rather than jointly optimizing future tree construction.}

A queue is processed when it reaches its target capacity or a timeout
expires. All queues contributing to the same parameter update are
generated under a common policy snapshot.

\subsection{Monte Carlo Estimation and Value Dispersion}
\label{sec:mc-dispersion}

Consider an expandable node \(v\) with \(n_v\) sampled children. Let
\(\widehat V_i\) be the finite-tree estimate of child \(i\) and
\(V_i^\star=V^\pi(s_i)\) its oracle continuation value. The empirical
parent baseline is
\(\widehat V_v=n_v^{-1}\sum_i\widehat V_i\), whereas \(V_v^\star\)
is the expected child value under the current policy.

Define the downstream error
\(e_{v,i}=\widehat V_i-V_i^\star\) and
\(\bar e_v=n_v^{-1}\sum_i e_{v,i}\). Its inherited contribution is
\[
    \mathcal{W}_v
    =
    \mathbb{E}\!\left[
        \frac{1}{n_v}
        \sum_{i=1}^{n_v}
        (e_{v,i}-\bar e_v)^2
        \,\middle|\,s_v
    \right].
\]
This term depends on sampled children and their downstream subtree
estimates, which are unavailable before expansion.

Let
\[
    \sigma_v^2
    =
    \operatorname{Var}_{U\sim\pi(\cdot\mid s_v)}
    \left[V^\pi(s_U)\right]
\]
denote prospective child-value dispersion. The expected
advantage-estimation error decomposes as
\begin{equation}
    \mathbb{E}\!\left[
        \frac{1}{n_v}
        \sum_{i=1}^{n_v}
        \left(
            \widehat A_{v,i}-A^\star_{v,i}
        \right)^2
        \,\middle|\,s_v
    \right]
    =
    \mathcal{W}_v+\frac{\sigma_v^2}{n_v}.
    \label{eq:advantage-error-decomposition}
\end{equation}
The derivation is provided in the Supplementary Document.

\rev{\textbf{Recursive error propagation.}
The local error decomposition in
Eq.~\eqref{eq:advantage-error-decomposition} does not account
for the propagation of value-estimation errors through
bottom-up backups.
We therefore condition on the existing reasoning forest,
a fixed policy, and a queue of non-ancestor-related
frontier nodes.
To isolate the controllable sampling error, we assign
newly sampled children their oracle values and fix all
unaffected value estimates.
Under independent on-policy sampling, the frontier error
$e_v=\widehat V_v-V_v^\star$ satisfies
$\mathbb E[e_v\mid\mathcal F]=0$ and
$\operatorname{Var}(e_v\mid\mathcal F)=\sigma_v^2/n_v$,
where $\mathcal F$ denotes the pre-expansion information.}

\rev{For an existing parent $a$, the value-estimation error
follows from the bottom-up backup rule:}
{\ifrevisions\color{blue}\fi
\begin{equation*}
    e_a=b_a+\frac{1}{n_a}
    \sum_{u\in\mathcal C(a)}e_u,
    \qquad
    b_a=\frac{1}{n_a}\sum_{u\in\mathcal C(a)}
    V_u^\star-V_a^\star.
\end{equation*}
}
\rev{Here, $b_a$ is fixed given the existing children.
Since the advantage-estimation error on edge $(a,u)$
is $e_u-e_a$, a unit perturbation at $u$ contributes
$1-1/n_a$ to its incoming edge and $-1/n_a$ to each
sibling edge.
The perturbation also propagates to $a$ with coefficient
$1/n_a$.
Let $w_u$ denote the cumulative squared influence of
a unit value perturbation at $u$ on existing edges.
We obtain}
{\ifrevisions\color{blue}\fi
\begin{equation*}
\begin{aligned}
    w_u
    &=\left(1-\frac{1}{n_a}\right)^2
      +\frac{n_a-1}{n_a^2}
      +\frac{w_a}{n_a^2}\\
&=1-\frac{1}{n_a}+\frac{w_a}{n_a^2},
    \qquad w_r=0,
\end{aligned}
\end{equation*}
}
\rev{where $a=\operatorname{pa}(u)$ and $r$ denotes a root.}

\rev{By linearity of the backup rule, the estimation error
on an existing edge $j$ can be expressed as
$c_j+\sum_{v\in\mathcal Q_q}h_{jv}e_v$, where $c_j$
is allocation-independent and $h_{jv}$ is the propagation
coefficient from frontier node $v$ to edge $j$.
Conditional centering and independence give}
{\ifrevisions\color{blue}\fi
\begin{equation*}
\begin{aligned}
    &\sum_{j\in\mathcal E_{\mathrm{old}}}
    \mathbb E\left[
        \left(c_j+\sum_{v\in\mathcal Q_q}h_{jv}e_v\right)^2
        \mid\mathcal F
    \right]\\
    &=C_0+
    \sum_{v\in\mathcal Q_q}
    \underbrace{\left(
        \sum_{j\in\mathcal E_{\mathrm{old}}}h_{jv}^2
    \right)}_{w_v}
    \frac{\sigma_v^2}{n_v}.
\end{aligned}
\end{equation*}
}
\rev{Under oracle-child evaluation, the expected squared
error summed over the new outgoing edges of $v$ is
$n_v\mathbb E[e_v^2\mid\mathcal F]=\sigma_v^2$,
which is allocation-independent.
Combining both edge sets and fixing the total edge count
$M$ gives}
{\ifrevisions\color{blue}\fi
\begin{equation*}
    \mathbb E[\mathcal L_{\mathrm{adv}}\mid\mathcal F]
    =C+\frac{1}{M}
    \sum_{v\in\mathcal Q_q}
    \frac{w_v\sigma_v^2}{n_v},
\end{equation*}
}
\rev{where $C$ collects all allocation-independent terms.
Thus, minimizing the conditional one-step advantage-estimation
error under the stated assumptions yields the following
rollout allocation problem.}

For each processing queue $\mathcal Q_q$, VDRA solves
\begin{equation}
\begin{aligned}
    \min_{\{n_v\}}\quad&
    \sum_{v\in\mathcal Q_q}
    {\ifrevisions\color{blue}\fi
    \frac{w_v\sigma_v^2}{n_v}}\\
    \text{s.t.}\quad&
    \sum_{v\in\mathcal Q_q}n_v\leq B_q,
    \qquad
    n_v\in\{n_{\min},\ldots,\bar n_v\}.
\end{aligned}
\label{eq:rollout-allocation}
\end{equation}
Here, $B_q=|\mathcal Q_q|n_{\mathrm{default}}$
is the shared rollout budget, and $\bar n_v$
combines the expansion limit and any redundancy-based cap.
\rev{The structural weights are computed recursively
in constant time per node using realized parent branching
counts.}
We solve the bounded integer problem exactly using
dynamic programming.

\paragraph{Structural interpretation.}
The recursion separates the immediate effect of a value perturbation on sibling advantages from its attenuated effect on ancestral edges. In particular, if $n_a=1$, the immediate contribution vanishes and $w_u=w_a$: a single-child backup introduces no new contrast between sibling directions. For a branching factor $n_a\geq2$, the immediate contribution is $1-1/n_a$, whereas the inherited contribution is discounted by $1/n_a^2$. By induction, $0\leq w_v\leq1$ for every node, since $w_r=0$ and $1-1/n_a+1/n_a^2\leq1$. Thus, structural influence does not grow without bound with tree depth. For a homogeneous tree with branching factor $b\geq2$, a node at depth $d$ has
\begin{equation*}
 w_d=\frac{b}{b+1}(1-b^{-2d}).
\end{equation*}
This special case shows that dispersion-only allocation is recovered up to a common factor when all eligible nodes have the same depth and branching history. Structural weighting is particularly relevant when adaptive expansion creates heterogeneous histories.

\paragraph{Marginal value of a rollout.}
Write $a_v=w_v\sigma_v^2$. Adding one child to a node with $n$ children reduces the allocation objective by $a_v/[n(n+1)]$. This reduction is nonnegative and decreases with $n$, providing a diminishing-returns interpretation of the integer problem. Starting from the lower bounds, selecting the largest feasible marginal reduction at each step is also exact: each node contributes a nonincreasing sequence of gains, and selecting a gain never requires skipping a larger preceding gain from that node. The upper bounds simply truncate these sequences. This gives an alternative characterization of the dynamic-programming optimum.

\subsection{Value-Dispersion Approximation}
\label{sec:dispersion-approximation}

Because \(\sigma_v^2\) is unknown before expansion, we approximate it using \(k_0\) short pilot children. \rev{Under a common bounded verifier $R(y)\in[0,1]$ on a shared continuation space (Supplementary Sec.~B), let $P_i$ and $P_j$ be full continuation distributions and $D_v(i,j)$ their TV distance. For $D_v(i,j)>0$, define the reward-alignment factor $\beta_{ij}=\sum_y R(y)(P_i(y)-P_j(y))/D_v(i,j)$, with $\beta_{ij}=0$ when the distance is zero. Then $|\beta_{ij}|\leq1$ and}
\begin{equation}
    {\ifrevisions\color{blue}\fi
    (V_i^\star-V_j^\star)^2=\beta_{ij}^2 D_v(i,j)^2.}
    \label{eq:value-tv-bound}
\end{equation}
\rev{For independent prospective children $U,U'$, the pairwise variance identity gives $\sigma_v^2=\eta_v C_v^\star$, where}
{\ifrevisions\color{blue}\fi
\[
\begin{aligned}
 C_v^\star &= \tfrac12\mathbb E[D^2],\\
 \eta_v &= \frac{\mathbb E[\beta_{UU'}^2D^2]}{\mathbb E[D^2]}\in[0,1],
 \quad D=D_v(U,U').
\end{aligned}
\]}
\rev{Set $\eta_v=0$ if $\mathbb E[D^2]=0$. TV measures distributional differences; $\eta_v$ captures their relevance to verifier outcomes. Estimating the latter requires additional reward information. We therefore use TV as a lightweight allocation signal and evaluate the resulting allocation directly, without requiring equal reward alignment across states.}

Computing full-continuation TV would remove the intended rollout
savings. Let \(P_i^{(m)}\) and \(P_j^{(m)}\) denote the next-\(m\)-token
distributions under pilots \(i\) and \(j\). We draw \(r\) support
samples from each and cross-score all samples under both prefixes.
Using
\(
|a-b|/(a+b)
=
|\tanh((\log a-\log b)/2)|
\),
we estimate
\begin{equation}
    \begin{aligned}
\widehat D_{v,ij}^{(m)} &= \frac{1}{2r}\sum_{z\in Z_i\cup Z_j}\\
&\quad\times
    \left|
    \tanh\left(
        \frac{
        \log P_i^{(m)}(z)-\log P_j^{(m)}(z)
        }{2}
    \right)
    \right|.
    \end{aligned}
    \label{eq:short-horizon-tv}
\end{equation}

Because shorter horizons leave more unobserved divergence, we use
\begin{equation}
    \widetilde D_{v,ij}^{(m)}
    =
    \widehat D_{v,ij}^{(m)}
    +
    \left(1-\widehat D_{v,ij}^{(m)}\right)
    \epsilon_{\mathrm{tail}}(m).
    \label{eq:tail-correction}
\end{equation}
For the training configuration \(m=32\), we use
\(\epsilon_{\mathrm{tail}}(32)=0.01\), \rev{a rounded operating coefficient informed by the held-out diagnostic ($0.01448$ at the $0.90$ normalized-residual quantile; Supplementary Sec.~D), rather than a universal bound.} Results for other
horizons are reported in the Supplementary Document.

Using the pairwise representation of variance, we define
\begin{equation}
    C_v
    =
    \frac{1}{2k_0(k_0-1)}
    \sum_{i \neq j}
    \left(\widetilde D_{v,ij}^{(m)}\right)^2.
    \label{eq:dispersion-proxy}
\end{equation}
\rev{In practice, VDRA uses $w_vC_v$ in place of $w_v\sigma_v^2$ in Eq.~\eqref{eq:rollout-allocation}. We evaluate this inexpensive signal through the MC-referenced allocation objective, Oracle regret, and parent-value MSE (Sec.~\ref{sec:allocation-mechanism}).}

The same distances are used for redundancy pruning. Pilots satisfying
\(\widetilde D_{v,ij}^{(m)}
\leq\epsilon_{\mathrm{truncation}}\), where
\(\epsilon_{\mathrm{truncation}}=0.02\), are treated as the same local
continuation direction. If \(k_v\) distinct directions remain, the
branching factor is capped by \(n_v\leq k_v\). Thus, \(C_v\)
redistributes the shared budget, while pruning limits locally redundant
expansion.

\begin{table*}[t]
\centering
\caption{Pass@1 (\%) on five mathematical reasoning benchmarks, mean $\pm$ SD over three independent training runs (2K evaluation context). The best mean within each model scale is shown in bold.}
\label{tab:main-results}
\small
\begin{tabular}{llcccccc}
\toprule
Model & Method & MATH-500 & AIME24 & AIME25 & OlympiadBench & AMC23 & Avg. \\
\midrule
\multirow{3}{*}{\shortstack[l]{DeepSeek-R1-\\Distill-Qwen-1.5B}}
 & GRPO & 63.7$\pm$0.5 & 7.8$\pm$1.9 & \textbf{13.3}$\pm$1.9 & 30.8$\pm$0.4 & 60.8$\pm$2.9 & 35.3$\pm$1.0 \\
 & SPO  & 77.5$\pm$0.8 & \textbf{12.2}$\pm$1.9 & \textbf{13.3}$\pm$3.3 & 31.6$\pm$0.3 & 70.8$\pm$3.8 & 41.1$\pm$1.8 \\
 & VDRA (Ours) & \textbf{78.3}$\pm$0.6 & 10.0$\pm$3.3 & \textbf{13.3}$\pm$3.3 & \textbf{36.8}$\pm$0.3 & \textbf{78.3}$\pm$1.4 & \textbf{43.4}$\pm$0.2 \\
\midrule
\multirow{3}{*}{\shortstack[l]{DeepSeek-R1-\\Distill-Qwen-7B}}
 & GRPO & 80.7$\pm$0.4 & 14.4$\pm$1.9 & 20.0$\pm$3.3 & 40.2$\pm$0.7 & 69.2$\pm$3.8 & 44.9$\pm$0.9 \\
 & SPO  & \textbf{83.8}$\pm$0.0 & 17.8$\pm$1.9 & 24.4$\pm$1.9 & 43.7$\pm$0.3 & 75.0$\pm$0.0 & 48.9$\pm$0.4 \\
 & VDRA (Ours) & 83.7$\pm$0.7 & \textbf{25.6}$\pm$1.9 & \textbf{27.8}$\pm$1.9 & \textbf{44.2}$\pm$0.3 & \textbf{80.8}$\pm$1.4 & \textbf{52.4}$\pm$0.5 \\
\bottomrule
\end{tabular}
\end{table*}
\subsection{Overall VDRA Training Procedure}
\label{sec:overall-algorithm}

Each expandable node first produces \(k_0\) pilot children, from which VDRA estimates \(C_v\) and the redundancy cap \(k_v\). The node is then inserted into a processing queue. A queue is processed when full or when its timeout expires. \rev{VDRA initializes $w_r=0$, retains default root expansion, and computes $w_u$ once for the siblings of each expanded parent using its realized branching count. It solves Eq.~\eqref{eq:rollout-allocation} with coefficients $w_vC_v$ and a fixed feasible budget.}

Each node is expanded with its assigned number of fresh continuations,
and newly eligible children repeat the same inspection and allocation
procedure until EOS or \(D_{\max}\). Finally, verifier rewards are
propagated bottom-up using Eq.~\eqref{eq:bottom-up-estimation}, and the
resulting segment advantages are used in the clipped policy update.
\rev{We randomly sample 512 segment examples per iteration and optimize Eq.~\eqref{eq:policy-update}. The allocation coefficients $w_vC_v$ determine the rollout counts, while the policy update uses the same per-segment clipping, reduction, and weighting as SPO. Pilot and support sampling are auxiliary costs outside the main-rollout budget.}
Detailed pseudocode is provided in the Supplementary Document.

\section{Experiments and Results}
\label{sec:experiments}

We conduct experiments to answer four research questions:
\textbf{(RQ1)} Does VDRA improve final reasoning performance over
trajectory-level and uniformly allocated segment-level optimization?
\textbf{(RQ2)} Does its adaptive rollout allocation improve training efficiency under a fixed computational budget?
\textbf{(RQ3)} Does the proposed proxy identify allocation-relevant
\rev{differences among reasoning nodes and improve parent-value estimation? \textbf{(RQ4)} Which components of VDRA contribute to the improvement?}
\rev{All runs use the $(6,6,6)$ tree configuration.}

\subsection{Experimental Setup}
\label{sec:experimental-setup}

\paragraph{Models and training data.}
We evaluate VDRA using DeepSeek-\allowbreak R1-\allowbreak Distill-\allowbreak Qwen-\allowbreak 1.5B and
DeepSeek-\allowbreak R1-\allowbreak Distill-\allowbreak Qwen-\allowbreak 7B. The 1.5B model serves as our primary
experimental backbone, on which we conduct the complete baseline
comparison, efficiency analysis, and ablation study. The 7B model is
used to examine whether the benefits of VDRA transfer to a larger
reasoning model. \rev{We additionally evaluate Qwen3-1.7B (thinking) with a broader baseline set.}

All methods are trained on the 12,000-problem MATH training split
\cite{hendrycks2021math,lightman2024verify}, which combines the
original 7,500 MATH training problems with 4,500 problems from the
original MATH test split. The remaining 500 held-out problems constitute MATH-500 and are used
only for evaluation. GRPO, SPO, and VDRA use exactly the same training
problems, prompt template, verifier, optimization steps, and maximum
generation length. The training
corpus, prompt counts, and exact optimization hyperparameters are reported in Supplementary Document.

\paragraph{Baselines.}
We compare VDRA with two directly controlled baselines.
\textbf{GRPO}~\cite{shao2024deepseekmathpushinglimitsmathematical}
performs response-level optimization over independently sampled complete
trajectories.
\textbf{SPO}~\cite{guo2025segmentpolicyoptimizationeffective}
uses verifier-grounded segment-level credit assignment but allocates
the same continuation count to eligible reasoning nodes.
This comparison isolates whether node-wise adaptive allocation improves
over both trajectory-level optimization and uniform segment-level
sampling.

\paragraph{Evaluation.}
We report Pass@1 performance on five mathematical reasoning benchmarks: MATH-500 \citep{hendrycks2021math,lightman2024verify}, AIME 2024 \citep{maa2024aime}, AIME 2025 \citep{maa2025aime}, OlympiadBench \citep{he2024olympiadbench} \rev{(\texttt{OE\_TO\_\allowbreak maths\_en\_\allowbreak COMP})}, and AMC 2023 \citep{maa2023amc}. We further evaluate training efficiency in terms of both the number of optimization iterations and wall-clock time. Additional implementation details, including decoding parameters, hardware configurations, and hyperparameter settings, are provided in the Supplementary Document.

\subsection{Main Results \rev{(RQ1)}}
\label{sec:main-results}

Table~\ref{tab:main-results} compares final checkpoints after the same
number of policy updates, \rev{averaged over three independent training runs per method} and evaluated
under the 2K evaluation context. This experiment measures optimization effectiveness; total-compute efficiency is evaluated below.

\rev{On the 1.5B model, VDRA improves the macro-average over SPO by 2.3 points (43.4 vs.\ 41.1), with the largest gains on OlympiadBench (+5.2) and AMC23 (+7.5); it ties on AIME25 and is lower on AIME24 (10.0 vs.\ 12.2), where variation across seeds is large. On the 7B model, VDRA improves the average by 3.5 points (52.4 vs.\ 48.9) and has the best mean on four of five benchmarks, with SPO marginally higher on MATH-500 (83.8 vs.\ 83.7). The across-seed SD of VDRA's average is at most 0.5 points, below both gains.}

\subsection{Training Efficiency \rev{(RQ2)}}
\label{sec:training-efficiency}

\begin{figure*}[t]
    \centering
    \includegraphics[width=0.80\textwidth]{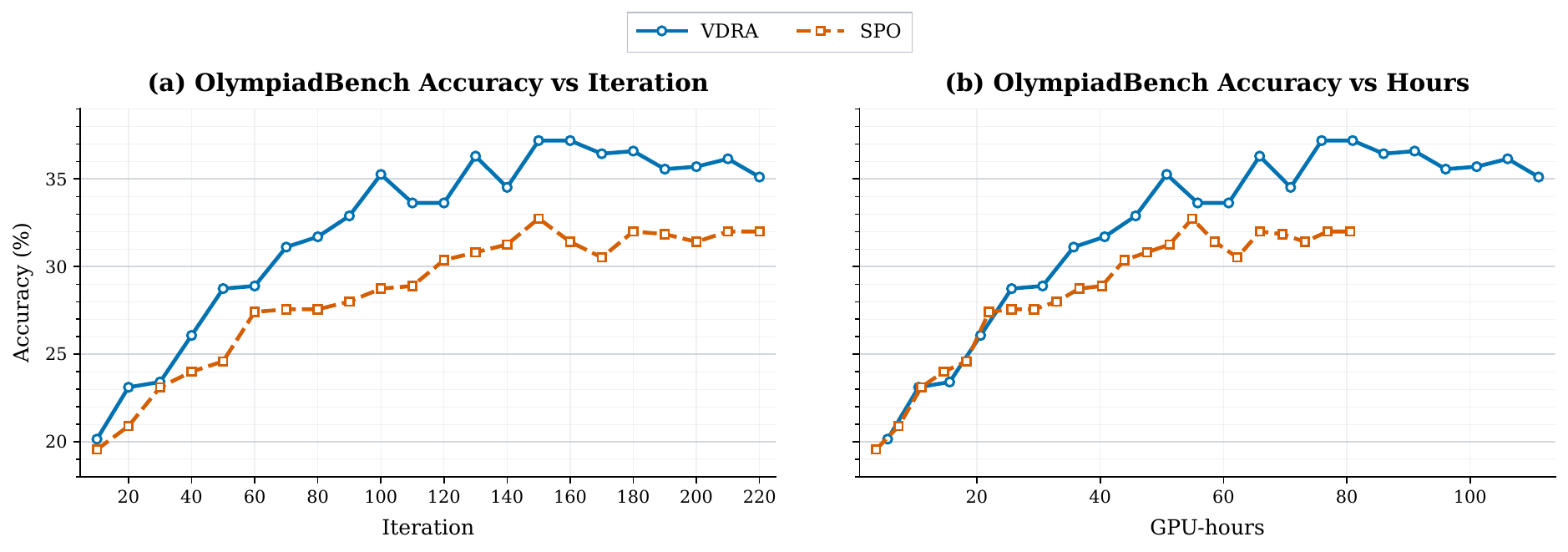}
    \caption{
        \textbf{Training efficiency on OlympiadBench for the 1.5B model.}
        \textbf{(a)} OlympiadBench accuracy versus optimization iteration.
        \textbf{(b)} OlympiadBench accuracy versus cumulative GPU-hours.
        VDRA improves faster than SPO and maintains a consistent
        advantage throughout training.
    }
    
    \label{fig:training-efficiency}
\end{figure*}

We next compare the training efficiency of VDRA and SPO on the 1.5B
model using OlympiadBench as a representative evaluation benchmark.
Figure~\ref{fig:training-efficiency} reports test accuracy as a function
of \textbf{optimization iteration} and \textbf{cumulative GPU-hours}.

As shown in Figure~\ref{fig:training-efficiency}(a), both methods
improve steadily during training, but VDRA rises faster and maintains a
clear advantage over SPO for most of the trajectory.
The gap becomes more visible after the early stage, where VDRA reaches
the mid-30\% range while SPO remains around the low-30\% range.
This result suggests that adaptive rollout allocation improves sample
efficiency with respect to training progress.

Figure~\ref{fig:training-efficiency}(b) shows a similar pattern when
performance is plotted against GPU-hours.
Although VDRA introduces additional overhead for dispersion estimation,
it still achieves higher OlympiadBench accuracy under comparable
wall-clock compute.
\rev{On one B200 GPU, episode generation takes 622 vs. 492 s/iteration (VDRA vs. SPO), including pilots, support sampling and scoring; policy updates take 168 vs. 167 s. Total time is 790 vs. 659 s (1.20$\times$), with negligible solver cost. VDRA generates about 4k child segments/iteration (6.4 segments/s during generation, 5.1 end-to-end). The GPU-hour curve already includes this overhead.}

Overall, the figure shows that VDRA is not only stronger in final
performance on OlympiadBench, but also more efficient throughout
training, both in terms of optimization progress and elapsed compute. Results under additional model configurations and
evaluation datasets are provided in the Supplementary Document.

\subsection{Why Does Adaptive Allocation Help? \rev{(RQ3)}}
\label{sec:allocation-mechanism}

We next test the mechanism underlying VDRA.
The analysis separates two questions:
whether the proxy preserves an allocation-relevant ordering of nodes,
and whether the resulting allocation improves the accuracy of
Monte Carlo value and advantage estimates.

\paragraph{Allocation relevance of the dispersion proxy.}
We conduct a frozen-policy diagnostic at training steps 50, 100, and
150.
For each checkpoint, we sample reasoning nodes from held-out problems
and estimate their prospective dispersion using the same short pilot
segments used by VDRA.
A nested, high-budget Monte Carlo procedure provides the reference
dispersion $\sigma_{v,\mathrm{MC}}^2$.
The diagnostic samples are not used for policy optimization.

In addition to rank correlation, we evaluate the allocation objective
induced by each estimator:
\begin{equation}
    J(\mathbf{n})
    =
    \sum_{v}
    \frac{\sigma_{v,\mathrm{MC}}^2}{n_v},
    \label{eq:diagnostic-allocation-objective}
\end{equation}
where all strategies use the same integer budget and the same lower and
upper bounds on $n_v$.
\rev{Unlike rank correlation, $J$ scores the allocation that each estimator induces, so it does not require the proxy to be on the same scale as $\sigma_v^2$.}

\begin{table}[t]
\centering
\caption{Allocation relevance of the dispersion proxy. $\rho_S$ is the Spearman correlation between the estimated and Monte Carlo dispersions. $\Delta J$ is the reduction in Equation~\ref{eq:diagnostic-allocation-objective} relative to uniform allocation under the same budget.}
\label{tab:proxy-allocation}
\begin{tabular}{ccc}
\toprule
Training step & $\boldsymbol{\rho_S(\hat{\sigma}^2,\sigma^2_{\mathrm{MC}})}$ & $\boldsymbol{\Delta J}$ \textbf{vs.\ Uniform} \\
\midrule
50  & 0.383 & 19.06\% \\
100 & 0.432 & 23.25\% \\
150 & 0.571 & 24.19\% \\
\bottomrule
\end{tabular}
\end{table}

Table~\ref{tab:proxy-allocation} shows moderate node-wise
correlation between the proxy and the Monte Carlo reference.
Nevertheless, the induced allocations reduce $J$ by
\rev{$19.1$--$24.2\%$} relative to uniform sampling.
\rev{The proxy is therefore useful for allocation without recovering the exact dispersion of each node.}

\begin{table}[t]
\centering
\caption{Change in MC-referenced $J$ relative to Uniform (\%, lower is better), with matched pilots, optimizer and budget. }
\label{tab:cheap-proxies}
\begin{tabular}{lccc}
\toprule
Proxy & Step 50 & Step 100 & Step 150 \\
\midrule
Entropy     & $-1.2$  & $0.0$   & $+1.8$  \\
NLL         & $-2.1$  & $+0.4$  & $+2.0$  \\
TV (VDRA)   & $-19.06$ & $-23.25$ & $-24.19$ \\
\bottomrule
\end{tabular}
\end{table}
\rev{Replacing $C_v$ with pilot entropy or negative log-likelihood (NLL) produces little reduction in $J$ (Table~\ref{tab:cheap-proxies}), unlike TV. Continuation discrepancies thus carry allocation-relevant information that these cheaper token-uncertainty signals lack. Under matched Oracle budgets and bounds, exact allocation agreement increases from 36.0\% (step 50) to 51.2\% (step 150). At steps 50/100/150, budget-normalized absolute allocation deviations are 13/11/9\%, missed Oracle boosts ($n_v>6$ for Oracle but $n_v\leq6$ for VDRA) are 16/11/7\%, and regret on MC-referenced $J$ is 17.4/8.5/6.6\%.}

\rev{At adaptive depths (excluding the uniform final expansion), the rollout count is $5.70\pm1.42$: 27\% of nodes receive fewer than six, 58\% exactly six, and 15\% more than six. The Gini coefficient is 0.120 (rising from 0.080 to 0.111 to 0.130 during training), with 95\% main-budget utilization. Of below-six nodes, 70\% hit redundancy caps; 72\% of above-six nodes lie in the top 40\% by independent MC dispersion.}

\paragraph{Effect on node-value estimation.}
We next examine whether proxy-based allocation improves the parent
node-value estimates used by the segment-level policy update.
At each frozen-policy checkpoint, Uniform, VDRA, and an Oracle allocator
operate under the same rollout budget and the same integer allocation
constraints.
The Oracle uses high-budget Monte Carlo dispersion estimates and is
included only as a diagnostic reference; it is not used during training.

For a parent node, the estimated value serves as the shared baseline for
all outgoing segment advantages.
Consequently, reducing its estimation error directly reduces the common
baseline error inherited by those local advantage estimates.
We therefore evaluate the accuracy of parent node-value estimation,
rather than the complete advantage or policy-gradient error.

We report the fraction of the attainable Uniform-to-Oracle reduction in
node-value MSE recovered by VDRA:
\begin{equation}
\operatorname{Recovery}
=
100
\cdot
\frac{
\operatorname{MSE}_{\mathrm{Uniform}}
-
\operatorname{MSE}_{\mathrm{VDRA}}
}{
\operatorname{MSE}_{\mathrm{Uniform}}
-
\operatorname{MSE}_{\mathrm{Oracle}}
}.
\label{eq:oracle-recovery}
\end{equation}

\begin{figure}[t]
    \centering
    \includegraphics[
        width=\columnwidth
    ]{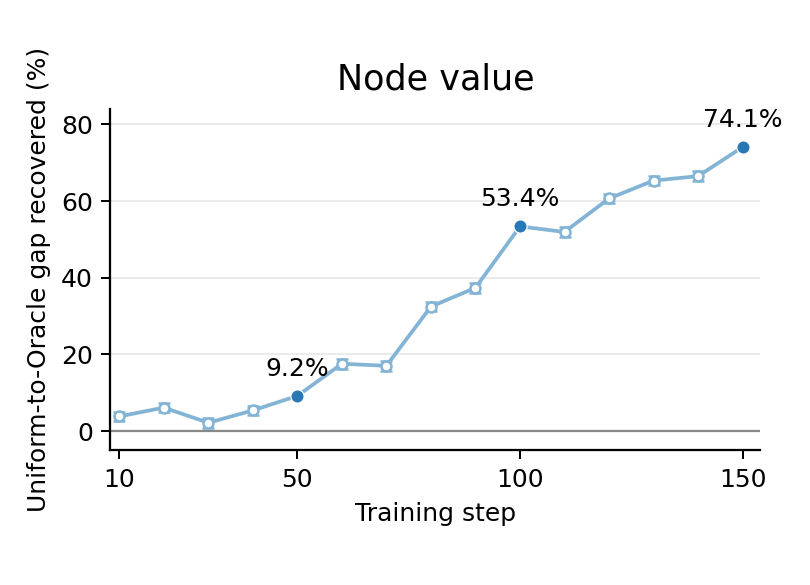}
    \caption{
        \textbf{Effect of VDRA on parent node-value estimation.}
        Fraction of the attainable Uniform-to-Oracle reduction in
        node-value MSE recovered by VDRA across frozen-policy
        checkpoints.
        Markers denote evaluated checkpoints, and error bars show
        problem-level bootstrap 95\% confidence intervals.
    }
    
    \label{fig:frozen-policy-node-value}
\end{figure}

Figure~\ref{fig:frozen-policy-node-value} shows that the benefit of
adaptive allocation becomes stronger over training.
At the highlighted early, middle, and late checkpoints, VDRA recovers
\rev{$9.2\%$, $53.4\%$, and $74.1\%$}, respectively, of the node-value MSE
reduction achieved by the Oracle allocator over Uniform allocation.
The early-stage gain is limited, whereas the middle- and late-stage
results recover a substantial fraction of the attainable improvement.

These results provide direct evidence that the VDRA allocation rule
improves Monte Carlo estimation of parent node values under a fixed
rollout budget.
Because these values form the shared baselines of sibling segment
advantages, the improvement targets a quantity directly used by the
segment-level update.
\rev{Because the policy is frozen and no parameter updates are performed, these gains directly measure the effect of rollout allocation on value estimation.}
\paragraph{Short-horizon approximation.}
We further examine whether the short-horizon estimate preserves the
information contained in the longer-horizon reference. As shown in
Table~\ref{tab:tv-proxy-validity}, increasing the inspected horizon from
\(m=8\) to \(m=60\) improves both numerical agreement and rank preservation:
the Pearson correlation increases from \(0.909\) to \(0.980\), while the
Spearman correlation increases from \(0.628\) to \(0.828\). Meanwhile, the
mean gap \(\mathbb{E}[D_L-D_m]\) decreases from \(0.0085\) to \(0.0027\).
These results indicate that short-horizon cross-likelihood comparisons
provide an informative and computationally lightweight approximation to the
longer-horizon continuation discrepancy.

\begin{table}[t]
    \centering
    \small
    \setlength{\tabcolsep}{6pt}
    \caption{
        Agreement between the short-horizon TV estimate \(D_m\) and the
        longer-horizon reference \(D_L\) \rev{($L=512$ tokens)} on 50 held-out MATH problems.
        Results are aggregated over complete nodes at depths \(0\)--\(2\).
        We use the fixed correction
        \(\widetilde D_m=D_m+(1-D_m)\epsilon_{\mathrm{tail}}\), with
        \(\epsilon_{\mathrm{tail}}=0.01\), throughout training. Since this
        correction is a monotonic affine transformation, the table reports
        correlations for \(D_m\), which are identical to those for
        \(\widetilde D_m\).
    }
    \label{tab:tv-proxy-validity}
    \begin{tabular}{cccc}
        \toprule
        \textbf{Horizon \(m\)}
        & \textbf{Pearson \(\uparrow\)}
        & \textbf{Spearman \(\uparrow\)}
        & \(\boldsymbol{\mathbb{E}[D_L-D_m]}\)
          \(\boldsymbol{\downarrow}\) \\
        \midrule
        8  & 0.909 & 0.628 & 0.0085 \\
        16 & 0.935 & 0.699 & 0.0063 \\
        32 & 0.954 & 0.773 & 0.0047 \\
        60 & \textbf{0.980} & \textbf{0.828} & \textbf{0.0027} \\
        \bottomrule
    \end{tabular}
\end{table}

\subsection{Component Ablations \rev{(RQ4)}}
\label{sec:ablation}

We isolate the two components for which directly controlled ablations
are available.
\textbf{Uniform allocation} retains the same queue construction,
segmentation rule, rollout limits, and segment-level policy update as
VDRA, but assigns the available budget equally across eligible nodes.
\rev{Uniform retains the redundancy cap; disabling both cap and adaptive allocation recovers SPO.}
\textbf{Without pruning} retains dispersion-guided allocation but
removes the branch-removal or expansion-capping mechanism.

The ablations use a reduced-cost training configuration.
Consequently, their absolute scores are not directly comparable with
Table~\ref{tab:main-results}; only differences among rows in
Table~\ref{tab:ablation} should be interpreted.
\begin{table}[h]
    \centering
    \small
    \caption{
        \textbf{Component ablations on the 1.5B model.}
        All variants use the same reduced-cost setting.
        Avg.\ is computed over the three benchmarks.
    }
    \label{tab:ablation}
    \resizebox{\columnwidth}{!}{
    \begin{tabular}{lcccc}
        \toprule
        \textbf{Variant}
        & \textbf{MATH-500}
        & \textbf{AMC23}
        & \textbf{OlympiadBench}
        & \textbf{Avg.} \\
        \midrule
        \rev{Neither (SPO)} & \rev{54.0} & \rev{32.5} & \rev{21.4} & \rev{36.0} \\
        Uniform allocation
        & 57.0 & 32.5 & 20.8 & 36.8 \\
        W/o pruning
        & 58.2 & \textbf{35.0} & 21.7 & 38.3 \\
        \textbf{Full VDRA}
        & \textbf{\rev{62.2}}
        & \textbf{35.0}
        & \textbf{\rev{22.8}}
        & \textbf{40.0} \\
        \bottomrule
    \end{tabular}
    }
\end{table}

Replacing dispersion-guided allocation with uniform allocation reduces
the average score from \rev{$40.0$ to $36.8$, a difference of $3.2$}
points.
Because the two variants share the same tree construction and policy
update, this comparison isolates the contribution of node-wise budget
allocation.
Removing pruning reduces the average by \rev{$1.7$} points.
\rev{The four conditions yield averages of 36.0 (neither), 36.8 (cap only), 38.3 (allocation only), and 40.0 (both), supporting complementary effects. Both components operate during tree expansion under the same policy update.}


\subsection{Robustness to Context Budget}
\label{sec:context-budget-results}

Finally, we examine whether the relative benefit of VDRA depends on the
maximum context budget.
Table~\ref{tab:context-budget-results} compares VDRA and SPO with
4K- and 32K-token limits using the 1.5B model.

\begin{table}[t]
\centering
\small
\setlength{\tabcolsep}{3.2pt}
\renewcommand{\arraystretch}{1.05}
\caption{
    \textbf{Robustness to context budget.}
    Pass@1 (\%) for SPO and VDRA using
    DeepSeek-\allowbreak R1-\allowbreak Distill-\allowbreak Qwen-\allowbreak 1.5B.
    Parenthetical values are absolute percentage-point differences
    relative to SPO.
}
\label{tab:context-budget-results}
\begin{tabular}{lrrrr}
\toprule
& \multicolumn{2}{c}{4K}
& \multicolumn{2}{c}{32K} \\
\cmidrule(lr){2-3}\cmidrule(lr){4-5}
\textbf{Benchmark}
& \textbf{SPO}
& \textbf{VDRA ($\Delta$)}
& \textbf{SPO}
& \textbf{VDRA ($\Delta$)} \\
\midrule

MATH-500 & 78.4 & \textbf{\rev{79.4}} {\scriptsize(\rev{+1.0})} & 79.0 & \textbf{80.0} {\scriptsize(+1.0)} \\
AIME24 & \textbf{16.7} & \textbf{\rev{16.7}} {\scriptsize(\rev{+0.0})} & 20.0 & \textbf{23.3} {\scriptsize(+3.3)} \\
AIME25 & \textbf{16.7} & \textbf{16.7} {\scriptsize(+0.0)} & 20.0 & \textbf{23.3} {\scriptsize(+3.3)} \\
OlympiadBench & 32.9 & \textbf{\rev{39.0}} {\scriptsize(\rev{+6.1})} & \rev{34.4} & \textbf{\rev{40.4}} {\scriptsize(\rev{+6.0})} \\
AMC23 & 72.5 & \textbf{\rev{82.5}} {\scriptsize(\rev{+10.0})} & 75.0 & \textbf{\rev{85.0}} {\scriptsize(\rev{+10.0})} \\
\midrule
\textbf{Average} & 43.4 & \textbf{\rev{46.9}} {\scriptsize(\rev{+3.4})} & 45.7 & \textbf{\rev{50.4}} {\scriptsize(\rev{+4.7})} \\
\bottomrule
\end{tabular}
\end{table}

VDRA improves the five-benchmark average by \rev{$3.4$} points with the
4K limit and by \rev{$4.7$} points with the 32K limit.
The benefit is therefore not restricted to a single context setting.
However, the improvement is not uniform across tasks: the two methods
tie on \rev{both AIME 2024 and} AIME 2025 at 4K, while the gains on MATH-500 remain modest \rev{(+1.0)} under
both context budgets.
The largest improvements are observed on OlympiadBench and AMC23.
Together with the main results, this experiment supports robustness in
macro-average performance\rev{, though not an improvement on every benchmark}.

\subsection{\rev{Comparison with Other Baselines}}
\label{sec:other-baselines}

\begin{figure}[!t]
\centering
\includegraphics[width=0.82\columnwidth]{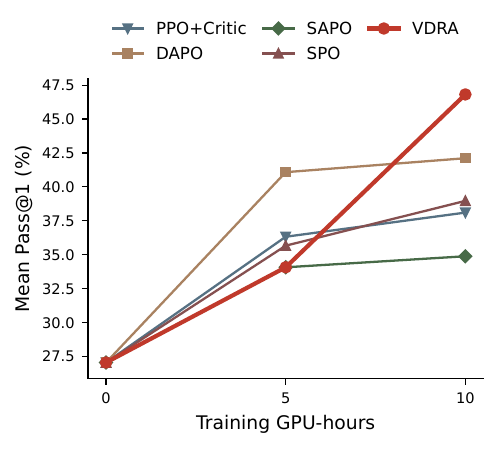}
\caption{\rev{Mean Pass@1 (\%) over five benchmarks versus training GPU-hours on Qwen3-1.7B (thinking). All methods start from the same checkpoint (0 GPU-hours).}}

\label{fig:baselines-gpuh}
\end{figure}

\rev{On Qwen3-1.7B (thinking), we compare VDRA with SPO, PPO with a learned critic, DAPO~\cite{yu2025dapo} and SAPO~\cite{gao2025sapo}, all starting from the same checkpoint. Figure~\ref{fig:baselines-gpuh} plots mean Pass@1 over MATH-500, AIME24, AIME25, OlympiadBench and AMC23 against training GPU-hours. After 10 GPU-hours, VDRA reaches the highest mean accuracy (46.8\%), ahead of DAPO (42.1\%), SPO (39.0\%), PPO with a critic (38.1\%) and SAPO (34.9\%). At 5 GPU-hours, DAPO leads (41.1\% vs.\ 34.1\% for VDRA): each VDRA iteration also pays for pilot generation and scoring, and its advantage appears later in training.}

\section{Conclusion}
We presented VDRA, a framework for budget-aware tree expansion in segment-level policy optimization. \rev{Starting from the edge-averaged advantage-estimation error, we showed that a node's Monte Carlo sampling error matters through the existing edges it affects via value backup, which yields an allocation objective weighting each node's child-value dispersion by its structural influence. A short-horizon TV proxy estimates this dispersion before expansion, without a learned evaluator or full continuations.}

\rev{Across three backbones, VDRA improves macro-average accuracy over uniform segment-level allocation, including at matched GPU-hours, and frozen-policy diagnostics show that it improves parent-value estimation independently of policy optimization. In future work, we plan to apply VDRA to other verifiable domains, such as code generation, and to larger models.}

\bibliographystyle{aaai2027}
\bibliography{references}
\clearpage


\section*{Supplementary material}

# Supplementary Document for
# VDRA: Value Dispersion-Guided Rollout Allocation for Segment-Level Policy Optimization

## Table of Contents



## A Recursive Monte Carlo Error Decomposition

This section derives the advantage-error decomposition used in the main paper and formalizes its recursive interpretation.

**Setup.** Consider an expandable node $v$. Its prospective children $U_{v,1}, \ldots, U_{v,n_v}$ are sampled independently under the policy snapshot used to construct the tree. For child $i$, let $\widehat{V}_i$ be the value obtained from finite downstream evaluation and let

$$V_i^\star = V^\pi(s_{U_{v,i}})$$

be the corresponding oracle continuation value under the same policy.

The empirical parent estimate and the population parent value are

$$\widehat{V}_v = \frac{1}{n_v} \sum_{i=1}^{n_v} \widehat{V}_i, \qquad V_v^\star = \mathbb{E}\left[V_i^\star \mid s_v\right].$$

Accordingly, the empirical and oracle segment advantages are

$$\widehat{A}_{v,i} = \widehat{V}_i - \widehat{V}_v, \qquad A_{v,i}^\star = V_i^\star - V_v^\star.$$

The former is available after finite tree evaluation, whereas the latter is defined using the oracle child value and the population parent value.

Let

$$\overline{V}_v^\star = \frac{1}{n_v} \sum_{i=1}^{n_v} V_i^\star$$

denote the empirical mean of the sampled oracle child values.

**Proposition 1** (Advantage-Error Decomposition)**.** *Define the sample-level node error*

$$\mathcal{E}_v = \frac{1}{n_v} \sum_{i=1}^{n_v} \left(\widehat{A}_{v,i} - A_{v,i}^\star\right)^2.$$

*Then*

$$\mathcal{E}_v = \mathcal{S}_v + \left(\overline{V}_v^\star - V_v^\star\right)^2,$$

*where*

$$\mathcal{S}_v = \frac{1}{n_v} \sum_{i=1}^{n_v} \left[\left(\widehat{V}_i - \widehat{V}_v\right) - \left(V_i^\star - \overline{V}_v^\star\right)\right]^2.$$

*Proof.* For each sampled child,

$$\begin{aligned}
\widehat{A}_{v,i} - A_{v,i}^\star &= \left(\widehat{V}_i - \widehat{V}_v\right) - \left(V_i^\star - V_v^\star\right) \\
&= \left[\left(\widehat{V}_i - \widehat{V}_v\right) - \left(V_i^\star - \overline{V}_v^\star\right)\right] + \left(V_v^\star - \overline{V}_v^\star\right).
\end{aligned}$$

The first bracket is centered across the sampled children because

$$\sum_{i=1}^{n_v} \left( \widehat{V}_i - \widehat{V}_v \right) = 0$$

and

$$\sum_{i=1}^{n_v} \left( V_i^\star - \overline{V}_v^\star \right) = 0.$$

Therefore, the cross term vanishes after averaging the squared discrepancies over $i$, yielding the stated decomposition. $\square$

Define the downstream estimation error

$$e_{v,i} = \widehat{V}_i - V_i^\star, \qquad \overline{e}_v = \frac{1}{n_v} \sum_{i=1}^{n_v} e_{v,i}.$$

Then the sample-level inherited distortion can equivalently be written as

$$\mathcal{S}_v = \frac{1}{n_v} \sum_{i=1}^{n_v} \left( e_{v,i} - \overline{e}_v \right)^2.$$

It also admits the pairwise representation

$$\mathcal{S}_v = \frac{1}{2n_v^2} \sum_{i,j} \left[ \left( \widehat{V}_i - \widehat{V}_j \right) - \left( V_i^\star - V_j^\star \right) \right]^2.$$

This form shows that a common shift in all child-value estimates does not affect the empirical advantages. What matters is whether finite downstream evaluation preserves the relative differences between sampled child directions.

Following the notation of the main paper, define the expected inherited contribution as

$$\mathcal{W}_v = \mathbb{E}\left[ \mathcal{S}_v \mid s_v \right] = \mathbb{E}\left[ \frac{1}{n_v} \sum_{i=1}^{n_v} \left( e_{v,i} - \overline{e}_v \right)^2 \,\middle|\, s_v \right].$$

**Corollary 1** (Expected Finite-Child Error)**.** *Define the prospective child-value dispersion*

$$\sigma_v^2 = \mathrm{Var}_{U \sim \pi(\cdot \mid s_v)} \left[ V^\pi(s_U) \right].$$

*If the prospective children are conditionally independent and identically distributed, then*

$$\mathbb{E}\left[ \mathcal{E}_v \mid s_v \right] = \mathcal{W}_v + \frac{\sigma_v^2}{n_v}.$$

*Equivalently,*

$$\mathbb{E}\left[ \frac{1}{n_v} \sum_{i=1}^{n_v} \left( \widehat{A}_{v,i} - A_{v,i}^\star \right)^2 \,\middle|\, s_v \right] = \mathcal{W}_v + \frac{\sigma_v^2}{n_v}.$$

*Proof.* By Proposition 1,

$$\begin{aligned} \mathbb{E}\left[ \mathcal{E}_v \mid s_v \right] &= \mathbb{E}\left[ \mathcal{S}_v \mid s_v \right] \\ &\quad + \mathbb{E}\left[ \left( \overline{V}_v^\star - V_v^\star \right)^2 \mid s_v \right]. \end{aligned}$$

The first term is $\mathcal{W}_v$ by definition. Since $\overline{V}_v^\star$ is the mean of $n_v$ conditionally i.i.d. samples with conditional expectation $V_v^\star$,

$$\mathbb{E}\left[ \left( \overline{V}_v^\star - V_v^\star \right)^2 \mid s_v \right] = \mathrm{Var}\left( \overline{V}_v^\star \mid s_v \right) = \frac{\sigma_v^2}{n_v}.$$

$\square$

The two terms correspond to different stages of Monte Carlo evaluation. The dispersion component $\sigma_v^2/n_v$ arises because only finitely many child directions are sampled from node $v$. In contrast, $\mathcal{W}_v$ is inherited from the finite downstream evaluation of those sampled children.

**Proposition 2** (Recursive Monte Carlo Control)**.** *Assume that each empirical child value is conditionally unbiased and that the child estimators are independent given their states. For any node $u$, define*

$$V_u^\star = V^\pi(s_u)$$

*and its value-estimation mean squared error as*

$$\tau_u^2 = \mathbb{E}\left[\left(\widehat{V}_u - V_u^\star\right)^2 \mid s_u\right].$$

*Then*

$$\mathcal{W}_v = \frac{n_v - 1}{n_v}\mathbb{E}_{U\sim\pi(\cdot|s_v)}\left[\tau_U^2\right].$$

*Moreover, if $\widehat{V}_v$ is obtained by averaging the $n_v$ child estimators, then*

$$\tau_v^2 = \frac{\mathbb{E}_{U\sim\pi(\cdot|s_v)}\left[\tau_U^2\right] + \sigma_v^2}{n_v}.$$

*Proof.* Conditioned on the sampled child states, the errors $e_{v,1}, \ldots, e_{v,n_v}$ are independent and have zero conditional mean. Since

$$\mathcal{S}_v = \frac{1}{n_v}\sum_{i=1}^{n_v}\left(e_{v,i} - \overline{e}_v\right)^2,$$

its conditional expectation is

$$\mathbb{E}\left[\mathcal{S}_v \mid U_{v,1:n_v}\right] = \frac{n_v - 1}{n_v^2}\sum_{i=1}^{n_v}\tau_{U_{v,i}}^2.$$

Taking expectation over the conditionally i.i.d. sampled children gives

$$\begin{aligned}
\mathcal{W}_v &= \mathbb{E}\left[\mathcal{S}_v \mid s_v\right] \\
&= \frac{n_v - 1}{n_v}\mathbb{E}_{U\sim\pi(\cdot|s_v)}\left[\tau_U^2\right].
\end{aligned}$$

For the second identity, consider one random child estimator $\widehat{V}_U$. Conditional unbiasedness implies

$$\mathbb{E}\left[\widehat{V}_U \mid s_U\right] = V_U^\star.$$

The law of total variance therefore gives

$$\begin{aligned}
\mathrm{Var}\left(\widehat{V}_U \mid s_v\right) &= \mathbb{E}\left[\mathrm{Var}\left(\widehat{V}_U \mid s_U\right) \mid s_v\right] \\
&\quad + \mathrm{Var}\left(V_U^\star \mid s_v\right) \\
&= \mathbb{E}_{U\sim\pi(\cdot|s_v)}\left[\tau_U^2\right] + \sigma_v^2.
\end{aligned}$$

Since $\widehat{V}_v$ averages $n_v$ conditionally independent child estimators,

$$\mathrm{Var}\left(\widehat{V}_v \mid s_v\right) = \frac{\mathbb{E}_{U\sim\pi(\cdot|s_v)}\left[\tau_U^2\right] + \sigma_v^2}{n_v}.$$

Conditional unbiasedness makes this variance equal to $\tau_v^2$, completing the proof. □

Proposition 2 explains the recursive structure of the method. When node $v$ is first expanded, its rollout count $n_v$ directly controls the finite-child dispersion component $\sigma_v^2/n_v$. The remaining contribution $\mathcal{W}_v$ depends on the quality of the downstream child estimators. When a sampled child $u$ is subsequently expanded, its own rollout allocation reduces the local Monte Carlo component $\sigma_u^2/n_u$ appearing in $\tau_u^2$. This improvement propagates upward through the inherited contribution $\mathcal{W}_v$. Repeated application of the same local allocation rule therefore controls Monte Carlo error recursively throughout the reasoning tree rather than at only one expansion level.

For allocation, VDRA aggregates the per-node estimation risks over the nodes in a processing queue:

$$\mathcal{R}_q(\{n_v\}) = \sum_{v\in\mathcal{Q}_q}\mathbb{E}\left[\mathcal{E}_v \mid s_v\right].$$

Because $\mathcal{W}_v$ depends on unknown downstream estimation errors and cannot be evaluated before expansion, VDRA optimizes the prospective component

$$\sum_{v\in\mathcal{Q}_q}\frac{\sigma_v^2}{n_v}.$$

This quantity is used as an allocation surrogate; the policy-training objective remains the clipped segment-level objective.

**Scope of the result.** The algebraic decomposition in Proposition 1 does not require unbiased child estimates. Conditional unbiasedness and independence are required only for Proposition 2. The expectation identity in Corollary 1 requires only conditionally i.i.d. sampling of the oracle child values.

With biased or correlated downstream estimators, additional bias and covariance terms appear in the recursive identity for $\mathcal{W}_v$ and $\tau_v^2$. Nevertheless, under the stated conditionally i.i.d. child-sampling model, the component

$$\frac{\sigma_v^2}{n_v}$$

continues to describe the finite-child Monte Carlo error caused by sampling only $n_v$ prospective child directions.

Selective reuse of terminal pilot branches is an implementation optimization outside the idealized conditionally i.i.d. sampling model. The algebraic decomposition remains exact, whereas the expectation identities may additionally contain selection effects.

# B Total-Variation Control of Continuation Values

This section establishes the value-gap bound used in the value-dispersion estimator. In particular, we show that when the terminal verifier reward is bounded in $[0, 1]$, the identity function

$$\psi(d) = d$$

provides a valid and tight universal mapping from total variation distance to value difference.

## Continuation distributions

Consider a node $v$ and two prospective child states $s_u$ and $s_{u'}$. Let $(\Omega, \mathcal{F})$ denote a common measurable space of downstream continuations, and let

$$P_u^\pi := \mathcal{L}(Y \mid s_u), \qquad P_{u'}^\pi := \mathcal{L}(Y \mid s_{u'})$$

be the full-continuation distributions induced by the current policy $\pi$.

We use the following condition.

**Assumption 1** (Continuation-measurable verifier)**.** *There exists a common measurable function $r : \Omega \to [0, 1]$ such that, for every candidate child state considered at node $v$,*

$$V^\pi(s_u) = \mathbb{E}_{Y \sim P_u^\pi}[r(Y)].$$

*In particular, the same function $r$ is used for all candidate child states.*

Assumption 1 is satisfied when the verifier depends only on the terminal object contained in the generated continuation, such as the final answer extracted from a completed mathematical solution. The binary-verifier setting corresponds to $r(Y) \in \{0, 1\}$.

We define total variation distance using the convention

$$D_{\mathrm{TV}}(P, Q) := \sup_{A \in \mathcal{F}} |P(A) - Q(A)|.$$

When $P$ and $Q$ admit densities $p$ and $q$ with respect to a common dominating measure, this is equivalently

$$D_{\mathrm{TV}}(P, Q) = \frac{1}{2} \int_\Omega |p(y) - q(y)| \, dy.$$

**Proposition 3** (Value difference controlled by total variation)**.** *Under Assumption 1, for any two prospective child states $s_u$ and $s_{u'}$,*

$$|V^\pi(s_u) - V^\pi(s_{u'})| \leq D_{\mathrm{TV}}\left(P_u^\pi, P_{u'}^\pi\right).$$

*Consequently, the choice*

$$\psi(d) = d, \qquad d \in [0, 1],$$

*satisfies*

$$|V^\pi(s_u) - V^\pi(s_{u'})| \leq \psi(D_{\mathrm{TV}}\left(P_u^\pi, P_{u'}^\pi\right)).$$

*Proof.* For brevity, write

$$P = P_u^\pi, \qquad Q = P_{u'}^\pi.$$

Since $0 \leq r(y) \leq 1$, the layer-cake representation gives

$$r(y) = \int_0^1 \mathbf{1}\{r(y) > t\} \, dt.$$

Therefore,

$$
\begin{aligned}
V^\pi(s_u) - V^\pi(s_{u'}) &= \int_\Omega r(y)\, dP(y) - \int_\Omega r(y)\, dQ(y) \\
&= \int_0^1 \left[P(r(Y) > t) - Q(r(Y) > t)\right] dt.
\end{aligned}
\tag{1}
$$

Taking absolute values and applying the triangle inequality,

$$
\begin{aligned}
|V^\pi(s_u) - V^\pi(s_{u'})| &\leq \int_0^1 |P(r(Y) > t) - Q(r(Y) > t)|\, dt \\
&\leq \int_0^1 D_{\mathrm{TV}}(P, Q)\, dt \\
&= D_{\mathrm{TV}}(P, Q).
\end{aligned}
\tag{2}
$$

This proves the result. □

## Binary-verifier interpretation

In the binary RLVR setting, define the success event

$$
\mathcal{S} := \{y \in \Omega : r(y) = 1\}.
$$

Then

$$
V^\pi(s_u) = P_u^\pi(\mathcal{S}), \qquad V^\pi(s_{u'}) = P_{u'}^\pi(\mathcal{S}).
$$

Hence the result follows directly from the definition of total variation:

$$
|V^\pi(s_u) - V^\pi(s_{u'})| = |P_u^\pi(\mathcal{S}) - P_{u'}^\pi(\mathcal{S})| \leq D_{\mathrm{TV}}\left(P_u^\pi, P_{u'}^\pi\right).
$$

**Remark** (Tightness of the identity mapping)**.** *The mapping $\psi(d) = d$ is a tight universal bound over all $[0, 1]$-valued verifier functions. By the definition of total variation, there exists an event, or a sequence of events, whose probability difference attains, or approaches, $D_{\mathrm{TV}}(P, Q)$. Choosing the binary verifier as the indicator of this event makes the corresponding value difference attain, or approach, the total variation distance. Therefore, without additional assumptions on the verifier, the identity mapping cannot be uniformly replaced by a strictly smaller function.*

**Corollary 2** (Total-variation upper bound on value dispersion)**.** *Let $U_v$ and $U_v'$ be conditionally independent prospective children sampled from node $v$. Define*

$$
D_v(U_v, U_v') := D_{\mathrm{TV}}\left(P_{U_v}^\pi, P_{U_v'}^\pi\right).
$$

*Then*

$$
\sigma_v^2 = \frac{1}{2}\mathbb{E}\left[\left(V^\pi(s_{U_v}) - V^\pi(s_{U_v'})\right)^2 \,\middle|\, s_v\right]
$$

*satisfies*

$$
\sigma_v^2 \leq \frac{1}{2}\mathbb{E}\left[D_v(U_v, U_v')^2 \,\middle|\, s_v\right].
$$

*Proof.* Proposition 3 implies

$$
\left|V^\pi(s_{U_v}) - V^\pi(s_{U_v'})\right| \leq D_v(U_v, U_v').
$$

Both sides are nonnegative, so squaring preserves the inequality. Taking the conditional expectation and multiplying by $1/2$ yields the result. □

## State-dependent verifier rewards

The use of a common reward function in Assumption 1 is essential. More generally, suppose that the two child states induce reward functions $r_u$ and $r_{u'}$ on the continuation space:

$$
V^\pi(s_u) = \mathbb{E}_{P_u^\pi}[r_u(Y)], \qquad V^\pi(s_{u'}) = \mathbb{E}_{P_{u'}^\pi}[r_{u'}(Y)].
$$

Define

$$
\epsilon_R(u, u') := \sup_{y \in \Omega} |r_u(y) - r_{u'}(y)|.
$$

Then

$$
|V^\pi(s_u) - V^\pi(s_{u'})| \leq D_{\mathrm{TV}}\left(P_u^\pi, P_{u'}^\pi\right) + \epsilon_R(u, u'). \tag{3}
$$

Thus, $\psi(d) = d$ follows as the special case $\epsilon_R(u, u') = 0$, corresponding to a common continuation-measurable verifier.

# C Tail-Corrected Approximation of Full-Continuation Distance

We next justify the tail-corrected total-variation quantity used to approximate the discrepancy between full downstream continuation distributions from a short inspected prefix.

Consider two prospective child states $s_u$ and $s_{u'}$. Let

$$P := P_u^{\pi}, \qquad Q := P_{u'}^{\pi}$$

denote their policy-induced distributions over complete downstream continuations. We write a continuation as

$$Y = (H_m, Z_m),$$

where $H_m$ contains the first $m$ generated tokens and $Z_m$ contains the remaining suffix. If a continuation terminates before token $m$, we append an absorbing end-of-sequence symbol so that $H_m$ is always well defined.

Let $P_m$ and $Q_m$ be the marginal distributions of $H_m$ under $P$ and $Q$, respectively. Define the inspected and full-continuation distances as

$$D_m := D_{\mathrm{TV}}(P_m, Q_m), \qquad D_{\mathrm{full}} := D_{\mathrm{TV}}(P, Q).$$

For each inspected prefix $h$, define the overlap mass

$$\omega_m(h) := \min\{P_m(h), Q_m(h)\}.$$

Under the convention

$$D_{\mathrm{TV}}(P_m, Q_m) = \frac{1}{2} \sum_h |P_m(h) - Q_m(h)|,$$

the total overlap mass satisfies

$$\begin{aligned} \sum_h \omega_m(h) &= \sum_h \min\{P_m(h), Q_m(h)\} \\ &= 1 - D_m. \end{aligned} \tag{4}$$

For any prefix $h$ with $\omega_m(h) > 0$, let

$$P_{>m}(\cdot \mid h) := \mathcal{L}_P(Z_m \mid H_m = h)$$

and

$$Q_{>m}(\cdot \mid h) := \mathcal{L}_Q(Z_m \mid H_m = h)$$

be the corresponding conditional tail distributions. Their conditional tail discrepancy is

$$\delta_{\mathrm{tail}}(h) := D_{\mathrm{TV}}\left(P_{>m}(\cdot \mid h), Q_{>m}(\cdot \mid h)\right).$$

When $D_m < 1$, define the normalized overlap distribution

$$\overline{\omega}_m(h) := \frac{\omega_m(h)}{1 - D_m}.$$

**Assumption 2** (Residual tail discrepancy)**.** *For the pair of continuation distributions under consideration,*

$$\mathbb{E}_{H \sim \overline{\omega}_m}\left[\delta_{\mathrm{tail}}(H)\right] \leq \epsilon_{\mathrm{tail}},$$

*for some* $\epsilon_{\mathrm{tail}} \in [0, 1]$.

Assumption 2 measures the additional divergence that may arise after the inspected tokens, conditioned on the two distributions having produced a prefix in their shared probability mass. A stronger sufficient condition is

$$\sup_{h : \omega_m(h) > 0} \delta_{\mathrm{tail}}(h) \leq \epsilon_{\mathrm{tail}}.$$

**Proposition 4** (Tail-corrected full-continuation bound)**.** *Under Assumption 2,*

$$D_m \leq D_{\mathrm{full}} \leq D_m + (1 - D_m)\epsilon_{\mathrm{tail}}.$$

*Consequently,*

$$\widetilde{D}_m := D_m + (1 - D_m)\epsilon_{\mathrm{tail}}$$

*is a valid upper bound on the full-continuation total variation distance.*

*Proof.* The lower bound follows from the data-processing property of total variation. Since $H_m$ is a deterministic function of the complete continuation $Y$,

$$D_m = D_{\mathrm{TV}}(P_m, Q_m) \leq D_{\mathrm{TV}}(P, Q) = D_{\mathrm{full}}.$$

We now prove the upper bound. For a fixed inspected prefix $h$, write

$$a_h = P_m(h), \qquad b_h = Q_m(h),$$

and let

$$p_h(z) = P_{>m}(z \mid h), \qquad q_h(z) = Q_{>m}(z \mid h).$$

The joint continuation distributions factorize as

$$P(h, z) = a_h p_h(z), \qquad Q(h, z) = b_h q_h(z).$$

For each $h$, decompose the difference between these two joint masses into a marginal-mass difference and a conditional-tail difference. Using the triangle inequality,

$$
\begin{aligned}
\frac{1}{2} \sum_z & |a_h p_h(z) - b_h q_h(z)| \\
&\leq \frac{1}{2}|a_h - b_h| + \min\{a_h, b_h\} D_{\mathrm{TV}}(p_h, q_h) \\
&= \frac{1}{2}|P_m(h) - Q_m(h)| + \omega_m(h)\delta_{\mathrm{tail}}(h).
\end{aligned}
\tag{5}
$$

Summing (5) over all inspected prefixes yields

$$
\begin{aligned}
D_{\mathrm{full}} &= \frac{1}{2} \sum_{h,z} |P(h, z) - Q(h, z)| \\
&\leq \frac{1}{2} \sum_h |P_m(h) - Q_m(h)| + \sum_h \omega_m(h)\delta_{\mathrm{tail}}(h) \\
&= D_m + \sum_h \omega_m(h)\delta_{\mathrm{tail}}(h).
\end{aligned}
\tag{6}
$$

For $D_m < 1$, using (4) and the normalized overlap distribution,

$$
\begin{aligned}
\sum_h \omega_m(h)\delta_{\mathrm{tail}}(h) &= (1 - D_m)\mathbb{E}_{H \sim \overline{\omega}_m} [\delta_{\mathrm{tail}}(H)] \\
&\leq (1 - D_m)\epsilon_{\mathrm{tail}}.
\end{aligned}
\tag{7}
$$

Substituting this result into (6) gives

$$D_{\mathrm{full}} \leq D_m + (1 - D_m)\epsilon_{\mathrm{tail}}.$$

If $D_m = 1$, then the claimed upper bound becomes

$$D_{\mathrm{full}} \leq 1,$$

which follows directly from the range of total variation. Therefore, the result holds for all $D_m \in [0, 1]$. $\square$

**Remark** (Overlap interpretation)**.** *The two terms in the bound have distinct interpretations. The term $D_m$ accounts for probability mass that has already diverged within the first $m$ tokens. The remaining shared mass is $1 - D_m$. Within this shared mass, the unobserved suffixes may diverge by at most $\epsilon_{\mathrm{tail}}$ on average. Their additional contribution is therefore bounded by*

$$(1 - D_m)\epsilon_{\mathrm{tail}}.$$

*This yields*

$$D_m + (1 - D_m)\epsilon_{\mathrm{tail}},$$

*rather than the looser additive expression $D_m + \epsilon_{\mathrm{tail}}$.*

**Remark** (Limiting cases)**.** *The correction has the expected limiting behavior:*

$$\epsilon_{\mathrm{tail}} = 0 \quad \Longrightarrow \quad \widetilde{D}_m = D_m,$$

*meaning that no additional divergence occurs after the inspected prefix, whereas*

$$\epsilon_{\mathrm{tail}} = 1 \quad \Longrightarrow \quad \widetilde{D}_m = 1,$$

*which recovers the trivial worst-case bound. Moreover,*

$$D_m \leq \widetilde{D}_m \leq 1.$$

**Corollary 3** (Tail-corrected value-gap bound)**.** *Suppose the verifier is a common $[0,1]$-valued function of the full continuation, as in Assumption 1. Then*

$$
\begin{aligned}
|V^{\pi}(s_u) - V^{\pi}(s_{u'})| &\leq D_{\text{full}} \\
&\leq D_m + (1 - D_m)\epsilon_{\text{tail}}.
\end{aligned}
\tag{8}
$$

*Thus, with*

$$
\widetilde{D}_m = D_m + (1 - D_m)\epsilon_{\text{tail}},
$$

*the identity mapping $\psi(d) = d$ gives*

$$
|V^{\pi}(s_u) - V^{\pi}(s_{u'})| \leq \psi(\widetilde{D}_m) = \widetilde{D}_m.
$$

**Finite-sample implementation.** Proposition 4 is stated for the exact inspected-horizon distance $D_m$. In practice, VDRA replaces $D_m$ with the finite-sample estimate $\widehat{D}_m$. Therefore,

$$
\widehat{D}_m + (1 - \widehat{D}_m)\epsilon_{\text{tail}}
$$

is an empirical proxy motivated by the exact-distance bound, rather than a certified finite-sample upper bound.

# D Tail-Correction Diagnostic

The inspected-horizon distance $\widehat{D}_{v,ij}^{(m)}$ compares only the first $m$ continuation tokens and may therefore underestimate the discrepancy that emerges over a longer continuation. We account for the unobserved suffix using the correction

$$
\widetilde{D}_{v,ij}^{(m)} = \widehat{D}_{v,ij}^{(m)} + \left(1 - \widehat{D}_{v,ij}^{(m)}\right)\epsilon_{\text{tail}}. \tag{9}
$$

This construction guarantees $\widetilde{D}_{v,ij}^{(m)} \in [0,1]$. It also applies a smaller absolute correction when the inspected-horizon distance is already close to one, thereby avoiding unnecessary saturation.

## Residual-tail diagnostic

Let $D_{v,ij}^{(L)}$ denote an empirical reference distance computed over a longer finite horizon $L$. We define the normalized positive residual as

$$
\rho_{v,ij}^{(m)} = \frac{\left[D_{v,ij}^{(L)} - \widehat{D}_{v,ij}^{(m)}\right]_+}{1 - \widehat{D}_{v,ij}^{(m)} + \delta}, \qquad \delta = 10^{-8}. \tag{10}
$$

For a target quantile $q$, we then define the corresponding diagnostic coefficient by

$$
\epsilon_{\text{tail}}^{(q)}(m) = Q_q\left(\left\{\rho_{v,ij}^{(m)}\right\}_{v,i,j}\right). \tag{11}
$$

For any candidate coefficient $\epsilon$, its empirical coverage is measured as

$$
\text{Cov}(\epsilon) = \frac{1}{N}\sum_{v,i,j} \mathbb{I}\left[D_{v,ij}^{(L)} \leq \widehat{D}_{v,ij}^{(m)} + \left(1 - \widehat{D}_{v,ij}^{(m)}\right)\epsilon + \delta\right]. \tag{12}
$$

Because the empirical residual distribution contains many tied or near-zero observations, the resulting coverage need not coincide exactly with the nominal quantile.

## Experimental setup

We evaluate the diagnostic using a frozen DeepSeek-R1-Distill-Qwen-1.5B policy on 50 held-out MATH prompts randomly sampled from a diagnostic split excluded from policy training. At each node, we sample $k_0 = 6$ pilot children and $r = 6$ support continuations per pilot. The resulting diagnostic set contains 2,040 pilot pairs collected across depths 0–2. We compare inspected horizons $m \in \{16, 32\}$ against a finite reference horizon of $L = 512$ tokens.

## Short- versus long-horizon agreement

Table 1 compares the inspected-horizon estimate $D_m$ with the finite-horizon reference $D_L$. Both horizons exhibit strong agreement with the reference, while extending the inspected horizon from $m = 16$ to $m = 32$ improves the Pearson correlation from $0.935$ to $0.954$ and the Spearman correlation from $0.699$ to $0.773$. The improvement in Spearman correlation is particularly pronounced, indicating that $m = 32$ better preserves the ordering of pilot-pair distances.

The mean signed gap $\mathbb{E}[D_L - D_m]$ also decreases from $0.0063$ to $0.0047$. Moreover, at $m = 32$, the $0.90$ and $0.95$ quantiles of the positive gap $[D_L - D_m]_+$ are only $2.73 \times 10^{-10}$ and $2.22 \times 10^{-7}$, respectively. Thus, for at least $95\%$ of the evaluated pilot pairs, any underestimation remaining after the first $32$ tokens is numerically negligible. Although the $0.99$ quantile remains larger, it also decreases from $0.0813$ at $m = 16$ to $0.0517$ at $m = 32$, showing that the longer inspected horizon reduces errors even within the upper tail.

We restrict the detailed residual-tail and coverage analysis to $m \in \{16, 32\}$, the two practical operating candidates. The broader correlation-only sweep over $m \in \{8, 16, 32, 60\}$ is reported in Table 3 of the main paper.

Table 1: Agreement between the inspected-horizon estimate $D_m$ and the finite-horizon reference $D_L$, aggregated across tree depths. Gap quantiles are computed for $[D_L - D_m]_+$.

| $m$ | **Pearson** | **Spearman** | $\mathbb{E}[\boldsymbol{D_L - D_m}]$ | $\boldsymbol{Q_{0.90}}$ | $\boldsymbol{Q_{0.95}}$ | $\boldsymbol{Q_{0.99}}$ |
|---|---|---|---|---|---|---|
| 16 | 0.935 | 0.699 | 0.0063 | $8.50 \times 10^{-9}$ | $3.46 \times 10^{-6}$ | 0.0813 |
| 32 | **0.954** | **0.773** | **0.0047** | $\mathbf{2.73 \times 10^{-10}}$ | $\mathbf{2.22 \times 10^{-7}}$ | **0.0517** |

Table 2: Quantile-derived tail coefficients and their empirical coverage, aggregated across depths.

| $m$ | $\boldsymbol{q = 0.90}$ | | $\boldsymbol{q = 0.95}$ | | $\boldsymbol{q = 0.99}$ | |
|---|---|---|---|---|---|---|
| | $\boldsymbol{\epsilon_{\text{tail}}}$ | **Coverage** | $\boldsymbol{\epsilon_{\text{tail}}}$ | **Coverage** | $\boldsymbol{\epsilon_{\text{tail}}}$ | **Coverage** |
| 16 | 0.29727 | 91.76% | 0.96863 | 95.05% | 0.99989 | 98.97% |
| 32 | **0.01448** | **93.63%** | 0.72174 | 95.05% | 0.99866 | 98.97% |

### Quantile and coverage analysis

Table 2 reports the coefficients obtained from three quantiles of the normalized residual distribution. At $q = 0.90$, increasing the inspected horizon from $m = 16$ to $m = 32$ reduces the estimated tail coefficient from $0.29727$ to $0.01448$. Together with the stronger correlations and smaller raw gaps reported above, this result supports $m = 32$ as a lightweight operating horizon.

The more conservative quantiles exhibit a different behavior. For $m = 32$, the estimated coefficients increase to $\epsilon_{\text{tail}}^{(0.95)} = 0.72174$ and $\epsilon_{\text{tail}}^{(0.99)} = 0.99866$. These large values reflect a small but heavy upper tail in the *normalized* residual distribution. They do not imply that most pilot pairs have large raw residuals. Indeed, the raw $0.95$ positive-gap quantile at $m = 32$ is only $2.22 \times 10^{-7}$.

The apparent discrepancy arises because the denominator in Eq. (10) becomes extremely small when $D_m$ is close to one. In such cases, even a negligible raw difference $D_L - D_m$ can produce a large normalized residual. Consequently, the upper normalized-residual quantiles are dominated by a small number of near-saturated pilot pairs rather than by systematic short-horizon underestimation.

### Choice of the training coefficient

For $m = 32$, the coefficient obtained from the $q = 0.90$ diagnostic is

$$\epsilon_{\text{tail}}^{(0.90)}(32) = 0.0144829.$$

We use the simple fixed value $\epsilon_{\text{tail}} = 0.01$ in all training runs. As shown in Table 3, this approximation has a negligible effect on empirical coverage. The exact $q = 0.90$ coefficient covers $1{,}910$ of the $2{,}040$ pilot pairs, whereas the fixed coefficient covers $1{,}909$ pairs. Their corresponding coverage rates are $93.63\%$ and $93.58\%$, respectively.

The $q = 0.95$ and $q = 0.99$ coefficients provide relatively limited additional coverage compared with the magnitude of the required correction. Increasing the coefficient from $0.01448$ to $0.72174$ raises coverage by only $1.42$ percentage points, while the $q = 0.99$ coefficient is effectively equal to one. As a result, the mean corrected distance increases to $0.99434$ and $0.99997$, respectively.

Although the correction in Eq. (9) remains monotonic for these coefficients, values close to one compress the distances of most pilot pairs into a narrow region near saturation. This compression reduces the ability of the proxy to distinguish nodes with different prospective value dispersions.

By contrast, the fixed value $0.01$ modifies each inspected-horizon estimate by only

$$\widetilde{D}_{v,ij}^{(m)} - \widehat{D}_{v,ij}^{(m)} = 0.01 \left(1 - \widehat{D}_{v,ij}^{(m)}\right).$$

It therefore introduces substantially less additional compression than the more conservative coefficients.

Overall, these results support $\epsilon_{\text{tail}} = 0.01$ as a lightweight operating choice. It covers $93.58\%$ of the observed pilot pairs, differs from the exact $q = 0.90$ coefficient by only one covered pair, and avoids the near-saturation produced by more conservative residual quantiles. This diagnostic uses a held-out, finite-sample, finite-horizon reference and should therefore be interpreted as empirical support for the selected operating point, rather than as a distribution-free or infinite-horizon coverage guarantee.

## E Implementation Details

**Models and training data.** We conduct full-parameter reinforcement learning on DeepSeek-R1-Distill-Qwen-1.5B and DeepSeek-R1-Distill-Qwen-7B. All methods are trained on the same 12,000-problem MATH corpus, consisting of the original 7,500 training problems and 4,500 problems from the original test split. The remaining 500 problems constitute MATH-500 and

Table 3: Comparison of the fixed training coefficient with quantile-derived alternatives at $m = 32$.

| **Setting** | $\boldsymbol{\epsilon}_{\textbf{tail}}$ | **Coverage** | $\mathbb{E}[\widetilde{\boldsymbol{D}}_{\boldsymbol{m}}]$ |
| --- | --- | --- | --- |
| Fixed training value | 0.01000 | 93.58% | 0.97986 |
| $q = 0.90$ | 0.01448 | 93.63% | 0.97995 |
| $q = 0.95$ | 0.72174 | 95.05% | 0.99434 |
| $q = 0.99$ | 0.99866 | 98.97% | 0.99997 |

are excluded from policy training. Across methods, we use the same problem prompts, answer-extraction rules, deterministic verifier, and maximum context length. Intermediate-state values are estimated exclusively from verifier-scored Monte Carlo continuations; no learned critic or process reward model is introduced.

Each policy iteration samples 32 distinct training problems without replacement within that iteration and constructs reasoning trees from their prompts. Following the SPO training pipeline, the generated tree edges are organized into a buffer of 512 segment-level examples. We perform one optimization epoch over this buffer before collecting the next batch under the updated policy. SPO and VDRA therefore share the same downstream buffer construction and segment-level optimization procedure, so the controlled difference lies primarily in how the rollout budget is assigned before the training examples are generated.

**Reasoning-tree construction.** The default tree has maximum depth three and nominal branching factors $(6, 6, 6)$. Under uniform allocation, every eligible node receives six child continuations at each expansion depth. For VDRA, the nominal factor six instead specifies the node's contribution to the shared queue budget. It is not a fixed per-node upper bound: a node may receive fewer continuations when redundant directions are detected, or more than six when it remains uncapped and unused budget is available from other nodes in the same queue.

Each reasoning segment contains at most 600 newly generated tokens, and the complete prompt–response sequence is restricted to a 2,048-token context window. When the remaining context is shorter than the nominal segment limit, the allowed generation length is reduced accordingly. During rollout collection, the policy parameters are frozen, ensuring that all segments contributing to one policy update are sampled from the same policy snapshot $\pi_{\theta_t}$. Training continuations use temperature $0.6$ and top-$p = 1.0$.

All compared tree-based methods use the same prompt batch, segmentation rule, maximum depth, nominal branching configuration, and main tree-expansion budget. This controlled setup isolates the effect of rollout allocation from differences in segmentation or training infrastructure. The implementation supports either adaptive or nominal uniform branching at the final expansion depth. In the reported configuration, we use nominal uniform branching at this depth and omit the auxiliary dispersion-estimation stage, since no further adaptive expansion is performed below the resulting children.

**VDRA dispersion estimation.** For each eligible non-final-depth node, VDRA first generates $k_0 = 6$ pilot branches, each containing at most 96 tokens. These pilots serve as short candidate continuations used to characterize prospective child directions before the final allocation is selected.

For every continuable pilot, we draw $r = 6$ likelihood-support samples and inspect their first $m = 32$ continuation tokens. A pilot's support set is reused when cross-scoring that pilot against the other candidates; separate support sets are not generated for every pair. These support continuations are used only for estimating pairwise distributional discrepancies and are not inserted into the reasoning tree or the segment-training buffer.

Pairwise continuation discrepancies are estimated with the likelihood-ratio-based `tanh` estimator, including the factor $1/2$ corresponding to the total-variation convention used in the main paper. The estimated distances are then mapped through the linear value-gap bound to construct the node-wise allocation proxy. This proxy is used to compare the relative rollout demand of queued nodes rather than to recover their exact value dispersions.

All reported runs use the fixed coefficient $\epsilon_{\text{tail}} = 0.01$. No online, checkpoint-specific, or run-specific calibration is performed during training. The held-out diagnostic in Section D evaluates this fixed operating value separately from the training procedure.

**Redundancy pruning and pilot reuse.** Pilot pairs whose corrected total-variation distance is at most $\epsilon_{\text{truncation}} = 0.02$ are treated as locally redundant. Because this pairwise relation need not be transitive, VDRA constructs a redundancy graph rather than directly forming equivalence classes. It repeatedly removes a pilot participating in the largest number of remaining redundant pairs until no redundant pair remains. Let $k_v$ denote the number of retained pilot directions.

The retained count caps the allocation only when redundancy is detected, i.e., when $k_v < k_0$. If all $k_0$ pilots remain distinct, the pilot count does not impose an upper bound, and the node may receive more than its nominal six-rollout contribution from the shared queue budget. Thus, pruning limits repeated local directions without preventing uncapped nodes from receiving additional rollout resources.

A pilot that reaches a terminal response during probing has already produced a complete verifier-evaluable child. Such a pilot is retained and counts toward the node's assigned rollout count rather than being discarded. If $t_v$ terminal pilots are retained after choosing $n_v^\star$, the remaining $n_v^\star - t_v$ children are sampled from the frozen rollout policy. Nonterminal pilots and likelihood-support samples are not included in the final child set used for value backup and policy optimization.

**Queue-wise rollout allocation.** VDRA maintains 32 concurrent allocation queues, each with capacity 16. After its dispersion score is computed, a node is inserted into the non-full queue with the fewest remaining slots, with ties broken by queue index. This rule preferentially fills queues that are already closest to dispatch.

A queue's timeout begins when its first node is inserted. The queue is processed when either its capacity is reached or its elapsed waiting time reaches $T = 1$ second. This mechanism allows nodes arriving at different rates to share rollout capacity without indefinitely delaying low-throughput frontier nodes. Root nodes participate in the same queue-wise allocation procedure as other expandable nodes.

For a dispatched queue $\mathcal{Q}_q$, the shared main-rollout budget is

$$B_q = 6|\mathcal{Q}_q|.$$

This is the sum of the nominal six-continuation contributions of its member nodes. Every eligible node receives at least $n_{\min} = 1$ continuation. VDRA redistributes the remaining budget subject to the node-specific redundancy caps. If a capped node cannot consume its provisional share, the residual budget is reassigned to another feasible node in the same queue rather than being discarded.

The queue-wise objective follows from the node-level error decomposition in Section A. Replacing the unknown prospective dispersion by the estimated coefficient $C_v$ yields a bounded separable integer problem over the nodes in the dispatched queue.

**Exact integer solver.** Starting from the per-node lower bounds, the solver repeatedly assigns one remaining rollout to the feasible node with the largest marginal objective reduction

$$\Delta_v(n) = \frac{C_v}{n} - \frac{C_v}{n+1} = \frac{C_v}{n(n+1)}.$$

Because these marginal gains are non-increasing in $n$, repeatedly selecting the largest currently feasible gain exactly solves the bounded separable allocation problem. The procedure therefore avoids continuous relaxation and heuristic rounding, while producing the same optimum as the bounded dynamic-programming formulation described in the main paper.

**Budget convention.** The main comparisons use a fixed-main-rollout convention. VDRA and its matched baselines receive the same nominal budget for full tree expansion. Pilot generation, support sampling, and cross-likelihood scoring are treated as auxiliary VDRA costs and are included in the separate wall-clock analysis rather than being treated as free computation.

This convention separates the effect of redistributing the principal tree-expansion budget from the overhead required to estimate the allocation proxy. The main accuracy comparison therefore evaluates how the same nominal rollout budget is distributed, whereas the efficiency analysis includes the complete pilot-generation and likelihood-scoring costs. Terminal pilots retained as completed children count toward the assigned main child set and are not counted twice.

**Policy optimization.** The policy is optimized with AdamW using a learning rate of $1 \times 10^{-6}$, zero weight decay, a linear warmup over the first $3\%$ of optimization steps, and a maximum gradient norm of $1.0$. The global optimizer batch size is 128 segment examples, with a per-device micro-batch size of two. Gradient accumulation is adjusted according to the number of GPUs used in each run so that the global batch size remains unchanged.

We use a clipped segment-level policy surrogate with clipping threshold $0.2$. Segment advantages are whitened within each training batch. Reward whitening, reward scaling, score normalization, and model dropout are disabled. KL regularization is also disabled in the reported runs ($\beta_{\mathrm{KL}} = 0$). Optimization uses bfloat16 precision and gradient checkpointing.

**Evaluation protocol.** We evaluate Pass@1 on MATH-500, AMC23, AIME 2024, AIME 2025, and OlympiadBench using a 2,048-token evaluation context. Each problem receives one response generated with deterministic greedy decoding at temperature zero. All methods use random seed 42 and the same prompt template, answer extractor, and deterministic verifier. No majority voting, verifier-guided selection, or other test-time response-selection procedure is used in the main comparison.

The supplemental Pass@$n$ analysis is conducted separately using stochastic decoding with temperature $0.6$ and top-$p = 1.0$.

**Hardware.** All experiments are conducted on NVIDIA B200 GPUs. Within each direct comparison, we keep the global training batch size, rollout settings, number of policy updates, and evaluation protocol fixed. Only the distributed micro-batch accumulation is adjusted when the number of active GPUs differs.

# F Computational Cost Analysis

VDRA introduces an auxiliary pilot-based scoring stage before determining the number of child continuations assigned to each expandable node. We evaluate the resulting computational overhead on the 1.5B model and compare it with uniform Segment Policy Optimization (SPO) under matched model, hardware, and policy optimization settings. Periodic evaluation is excluded from all reported timings.

**Computational setting.** Uniform SPO generates up to six continuations from each expandable node. VDRA retains the corresponding nominal rollout budget at the allocation-queue level but distributes the available continuations non-uniformly across eligible nodes. Before solving the allocation problem, VDRA generates six short pilot branches for each candidate node and six likelihood-support samples for each prospective continuation distribution.

All statistics are computed over steady-state training iterations 1–63. The initial iteration 0 is excluded to remove initialization and system warm-up effects. Runtime is divided into two aggregate components: episode generation, which includes reasoning-tree construction and the auxiliary VDRA scoring operations, and the subsequent policy-training step.

As shown in Table 5, VDRA requires an average of approximately $790$ seconds, or $13.2$ minutes, per training iteration, compared with $659$ seconds, or $11.0$ minutes, for uniform SPO. Despite the additional pilot generation, likelihood-support sampling, and dispersion-based scoring, the end-to-end wall-clock cost increases by only $19.8\%$, corresponding to a relative cost of approximately $1.20\times$. Thus, the auxiliary allocation mechanism introduces a moderate computational overhead rather than a proportional increase in total training time.

At these average iteration times, $100$ training iterations require approximately $21.9$ wall-clock hours for VDRA and $18.3$ wall-clock hours for SPO, a difference of approximately $3.6$ hours. The corresponding GPU-hour cost scales proportionally with the number of active NVIDIA B200 devices. Overall, the measured overhead remains limited relative to the additional computation required to evaluate node-wise rollout utility and perform adaptive allocation.

The bounded integer allocation solver itself contributes negligible computational cost. Its accumulated execution time across ten profiled reasoning trees is approximately $3.2 \times 10^{-5}$ seconds, several orders of magnitude below the cost of model inference. The additional runtime of VDRA is therefore associated primarily with pilot and support generation, cross-likelihood evaluation, dispersion-score computation, and the downstream training workload induced by the adaptively constructed reasoning trees, rather than with the discrete allocation optimization. Consequently, the allocation problem can be solved exactly without introducing a meaningful optimization-side bottleneck.

# G Additional Experimental Results

## Pass@$n$ Performance

We further evaluate the ability of VDRA to produce a correct solution when multiple independent responses are available. In this experiment, we sample up to eight independent responses per problem using temperature $0.6$ and top-$p = 1.0$, under the same 2,048-token context and deterministic verifier. Table 6 reports Pass@$n$ for $n \in \{1, 2, 4, 8\}$ using the 1.5B model under the same 2K evaluation context as the main results. The Pass@1 column reproduces the greedy evaluation from the main paper, whereas Pass@$n$ for $n > 1$ uses stochastic decoding.

Table 6: **Pass@$n$ performance of VDRA on the 1.5B model.** Higher values indicate a greater probability of obtaining at least one correct solution within the corresponding number of sampled responses.

| Benchmark | Pass@1 | Pass@2 | Pass@4 | Pass@8 |
| --- | ---: | ---: | ---: | ---: |
| MATH-500 | 78.0 | 82.0 | 85.0 | 87.2 |
| AIME24 | 13.3 | 16.7 | 23.3 | 26.7 |
| AIME25 | 13.3 | 16.7 | 23.3 | 26.7 |
| OlympiadBench | 37.2 | 43.3 | 48.4 | 53.0 |
| AMC23 | 77.5 | 85.0 | 90.0 | 95.0 |

Performance increases consistently as the sampling budget grows. The improvement is particularly visible on OlympiadBench, where Pass@8 exceeds Pass@1 by 15.8 percentage points, indicating that the policy frequently generates a correct solution among multiple reasoning attempts even when a single sample is unsuccessful. AMC23 similarly increases from 77.5 to 95.0, while MATH-500 already achieves strong single-sample performance and therefore exhibits a smaller but consistent gain. The improvements on AIME24 and AIME25 show that additional sampling also increases the probability of solving the more challenging competition-level problems.

## Additional Training-Efficiency Results

To complement the training-efficiency analysis in the main paper, we report additional Pass@1-versus-GPU-hour curves on MATH-500 and OlympiadBench across the available model scales and rollout configurations in Figures 1 and 2, respectively. The absolute GPU-hour ranges are not directly comparable across all panels because these runs were executed using different numbers of NVIDIA B200 GPUs; each panel should therefore be interpreted as a within-configuration comparison between VDRA and SPO.

All configurations use a maximum tree depth of three. Configuration $bbb$ denotes the nominal depth-wise branching factors $(b, b, b)$. Thus, configurations 444, 666, and 888 correspond to $(4, 4, 4)$, $(6, 6, 6)$, and $(8, 8, 8)$, respectively.

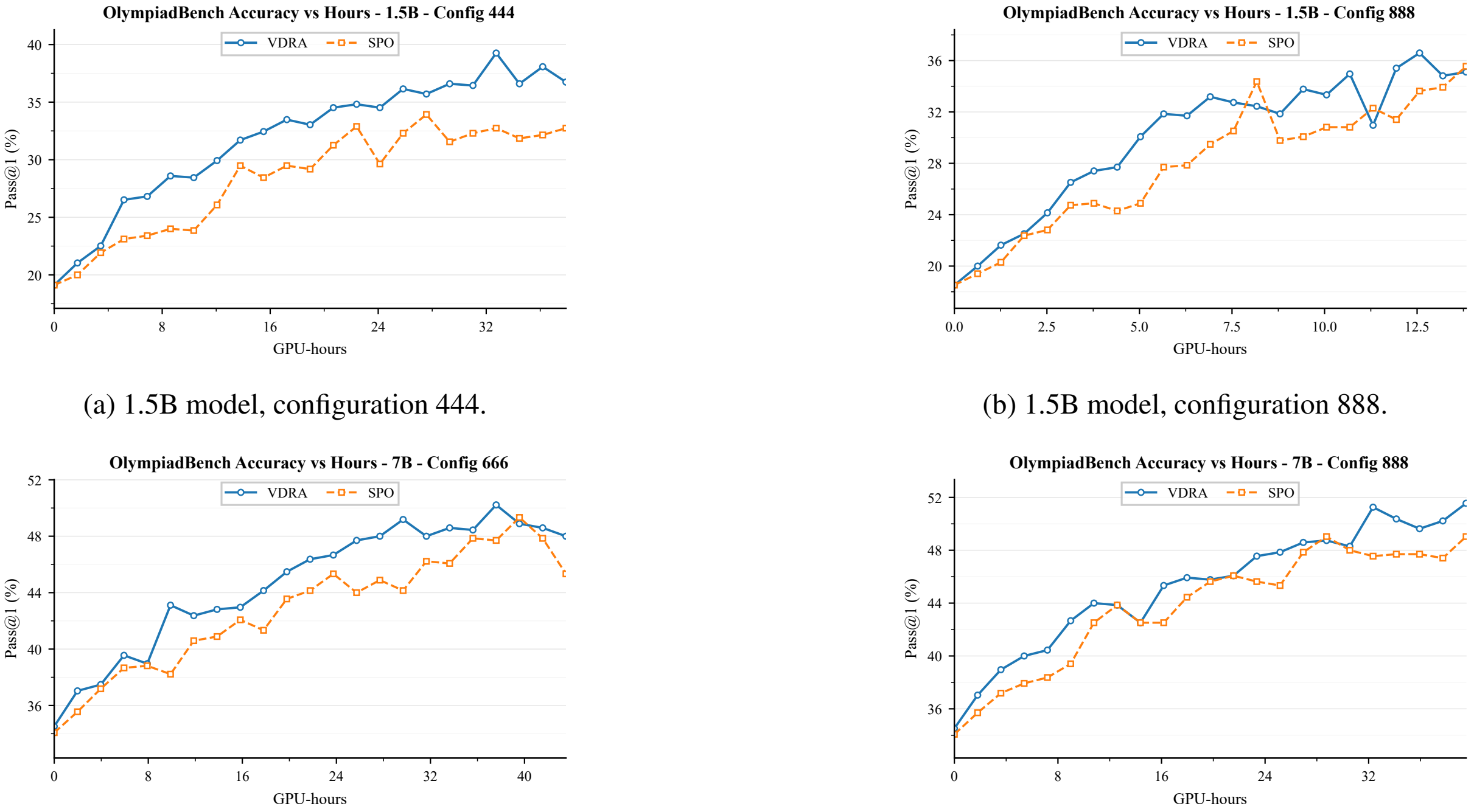


(a) 1.5B model, configuration 444.

(b) 1.5B model, configuration 888.

(c) 7B model, configuration 666.

(d) 7B model, configuration 888.

Figure 1: **Additional training-efficiency results on OlympiadBench.** Pass@1 is reported as a function of cumulative GPU-hours for VDRA and uniform SPO under the available model scales and rollout configurations.

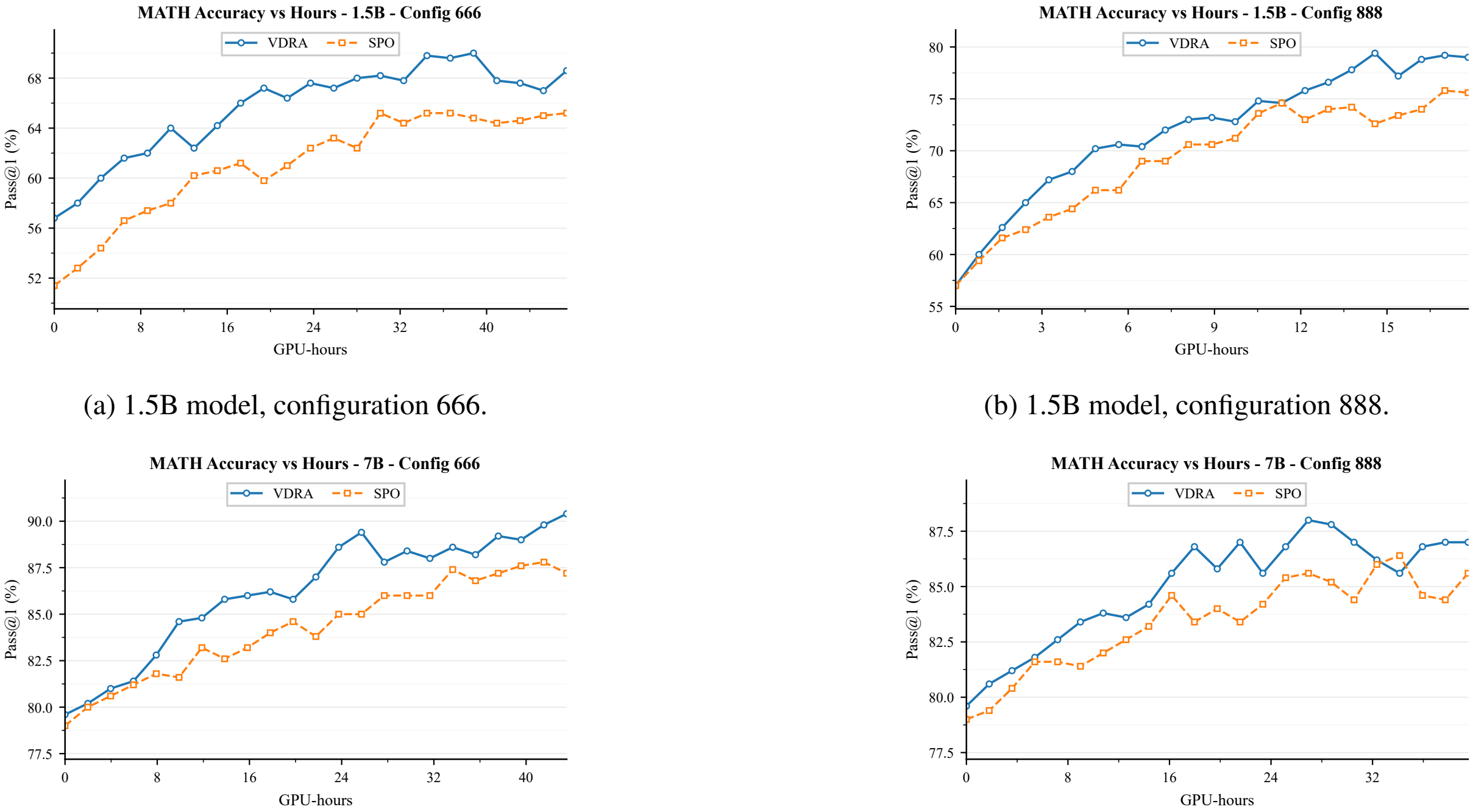


(a) 1.5B model, configuration 666.

(b) 1.5B model, configuration 888.

(c) 7B model, configuration 666.

(d) 7B model, configuration 888.

Figure 2: **Additional training-efficiency results on MATH-500.** Pass@1 is reported as a function of cumulative GPU-hours for VDRA and uniform SPO under the available model scales and rollout configurations.

Table 4: **Main implementation and training hyperparameters.** The same settings are used for the 1.5B and 7B models unless otherwise stated.

| **Setting** | **Value** |
| --- | --- |
| *Training and tree construction* | |
| Training problems per iteration | 32 |
| Segment examples per iteration | 512 |
| Tree depth | 3 |
| Nominal branch factors | $(6, 6, 6)$ |
| Maximum segment length | 600 tokens |
| Model context length | 2,048 tokens |
| Training temperature | $0.6$ |
| Training top-$p$ | $1.0$ |
| *VDRA allocation* | |
| Pilot branches $k_0$ | 6 |
| Likelihood samples per candidate | 6 |
| Pilot-segment length | 96 tokens |
| Discrepancy horizon $m$ | 32 tokens |
| Redundancy threshold | $0.02$ |
| Tail coefficient $\epsilon_{\text{tail}}$ | $0.01$ |
| Minimum allocation $n_{\min}$ | 1 |
| Allocation queues | 32 |
| Queue capacity | 16 nodes |
| Queue timeout | 1 second |
| Integer allocation | Exact bounded marginal gain |
| Budget convention | Fixed main-rollout budget |
| *Policy optimization* | |
| Optimizer | AdamW |
| Learning rate | $1 \times 10^{-6}$ |
| Weight decay | $0$ |
| Warmup ratio | $0.03$ |
| Maximum gradient norm | $1.0$ |
| Global training batch size | 128 |
| Per-device micro-batch size | 2 |
| Optimization epochs per iteration | 1 |
| Policy clipping threshold | $0.2$ |
| KL coefficient $\beta_{\text{KL}}$ | $0.0$ |
| Numerical precision | bfloat16 |
| *Evaluation* | |
| Responses per problem | 1 |
| Evaluation temperature | $0$ |
| Evaluation context length | 2,048 tokens |
| Default random seed | 42 |
| Hardware | NVIDIA B200 GPU(s) |

Table 5: Wall-clock time per training iteration on the 1.5B model. Values are reported as mean $\pm$ sample standard deviation over steady-state iterations 1–63.

| **Component** | **SPO** | **VDRA** |
| --- | ---: | ---: |
| Episode generation | $492 \pm 64$ s | $622 \pm 54$ s |
| Policy-training step | $167 \pm 22$ s | $168 \pm 50$ s |
| **Total training time** | $\mathbf{659 \pm 77}$ s | $\mathbf{790 \pm 88}$ s |
| Relative total cost | $1.00\times$ | $1.20\times$ |

# H Training Algorithm

Algorithm 1: VDRA Training with Queue-Structured Rollout Allocation

**Require:** Policy $\pi_\theta$, prompts $\mathcal{X}$, segmentation rule $\Phi$, maximum depth $D_{\max}$, queue capacity $Q$, timeout $T$, nominal node budget $b$, minimum allocation $n_{\min}$, pilot count $k_0$, support count $r$, inspected horizon $m$, $\epsilon_{\text{tail}}$, and $\epsilon_{\text{truncation}}$

```
for each training iteration $t$ do
  Freeze $\pi_{\theta_t}$; initialize frontier $\mathcal{I}$ and queue set $\mathfrak{Q}$
  while $\mathcal{I} \neq \varnothing$ or $\mathfrak{Q} \neq \varnothing$ do
    for each newly expandable node $v \in \mathcal{I}$ do
      if $\mathrm{depth}(v) = D_{\max} - 1$ then
        Sample $b$ fresh final-depth children and attach them to $v$
      else
        Sample $k_0$ pilot children $\{s_{v,i}\}_{i=1}^{k_0} \sim \pi_{\theta_t,\Phi}(\cdot \mid s_v)$
        For each pilot $i$, sample a support set $\mathcal{Z}_{v,i} \sim (P_{v,i}^{(m)})^r$
        for each pair $1 \leq i < j \leq k_0$ do
          Estimate $\widehat{D}_{v,ij}^{(m)}$ by cross-scoring $\mathcal{Z}_{v,i} \cup \mathcal{Z}_{v,j}$, and set
            $$\widetilde{D}_{v,ij}^{(m)} \leftarrow \widehat{D}_{v,ij}^{(m)} + (1 - \widehat{D}_{v,ij}^{(m)})\epsilon_{\text{tail}}$$
        end for
        Compute $C_v \leftarrow [k_0(k_0 - 1)]^{-1} \sum_{i<j} (\widetilde{D}_{v,ij}^{(m)})^2$
        Form the redundancy graph with $(i, j) \in E_v$ iff $\widetilde{D}_{v,ij}^{(m)} \leq \epsilon_{\text{truncation}}$
        Greedily remove a maximum-degree pilot until $E_v = \varnothing$; let $k_v$ be the number retained
        Insert $(v, C_v, k_v)$ into an available queue
      end if
    end for
    Set $\mathcal{I} \leftarrow \varnothing$
    for each full or timed-out queue $\mathcal{Q}_q$ do
      Set $B_q \leftarrow b|\mathcal{Q}_q|$ and
        $$u_{v,q} \leftarrow \begin{cases} k_v, & k_v < k_0, \\ B_q - (|\mathcal{Q}_q| - 1)n_{\min}, & k_v = k_0 \end{cases}$$
      Solve
        $$\{n_v^\star\} \leftarrow \arg\min_{\{n_v\}} \sum_{v \in \mathcal{Q}_q} \frac{C_v}{n_v} \quad \text{s.t.} \quad \sum_{v \in \mathcal{Q}_q} n_v = \min\left\{ B_q, \sum_{v \in \mathcal{Q}_q} u_{v,q} \right\}, \quad n_{\min} \leq n_v \leq u_{v,q}.$$
      for each $v \in \mathcal{Q}_q$ do
        Retain the reusable terminal pilots and sample the remaining $n_v^\star - t_v$ child segments freshly; add newly eligible children to $\mathcal{I}$
      end for
      Remove $\mathcal{Q}_q$ from $\mathfrak{Q}$
    end for
    if $\mathcal{I} = \varnothing$ then
      Dispatch all remaining non-empty queues
    end if
  end while
  Set leaf values $\widehat{V}(s_\ell) \leftarrow R(x, y_\ell)$ and propagate $\widehat{V}(s_v) \leftarrow |\mathcal{C}(v)|^{-1} \sum_{u \in \mathcal{C}(v)} \widehat{V}(s_u)$
  Compute $\widehat{A}_{v,u} \leftarrow \widehat{V}(s_u) - \widehat{V}(s_v)$ and update $\pi_\theta$ using the clipped objective
end for
```


\end{document}